\documentclass[sigconf,nonacm,screen]{acmart}

\usepackage{booktabs}
\usepackage{algorithm}
\usepackage{algorithmic}
\usepackage{threeparttable}
\usepackage{multirow}
\usepackage{newfloat}
\usepackage{listings}
\usepackage{xcolor}
\usepackage{colortbl}
\usepackage{subcaption}
\usepackage{balance}
\usepackage{natbib}

\definecolor{tblhead}{HTML}{EAF0F6}
\definecolor{tblsub}{HTML}{F3F6FA}
\definecolor{tblstripe}{HTML}{F8FAFC}
\definecolor{tblhi}{HTML}{ECF5EE}
\definecolor{tblwarn}{HTML}{FDF3E7}
\renewcommand\footnotetextcopyrightpermission[1]{}
\newcommand{\T}{\mathcal{T}}

\newcommand{\Probe}{\mathcal{P}}
\newcommand{\Loss}{\mathcal{L}}
\newcommand{\AUC}{\mathrm{AUC}}

\newcommand{\seq}{\mathrm{seq}}
\newcommand{\cum}{\mathrm{cum}}

\newcommand{\tea}{\mathrm{tea}}
\newcommand{\stu}{\mathrm{stu}}

\begin{document}

\title{Beyond Closed Vocabularies:\\ A Benchmark for Continual Knowledge Tracing}

\author{Chaofan Pan\textsuperscript{\rm 1},
    Yifei Wen\textsuperscript{\rm 2},
    Xiangkun Wang\textsuperscript{\rm 1},
    Xuemei Cao\textsuperscript{\rm 1},
    Xin Yang\textsuperscript{\rm 1}*
}
\affiliation{%
  \textsuperscript{\rm 1}Southwestern University of Finance and Economics \qquad
    \textsuperscript{\rm 2}Sichuan University
  \country{China}
}
\email{pan.chaofan@foxmail.com,
    backywen@163.com,
    xiangkunwang18@gmail.com,\\
    caoxuemei.qpz@gmail.com,
    yangxin@swufe.edu.cn}

\begin{abstract}
Knowledge tracing estimates learner knowledge from educational interaction sequences. Online platforms continually introduce new exercises, yet standard benchmarks rarely specify when an exercise identity becomes directly addressable as interactions unfold over time. Under the same chronological split, constructing a global item index in advance versus expanding the vocabulary strictly through training history alters which identities are exposed at every evaluation boundary.
In this paper, we formalize this distinction through a dynamic item-incremental benchmark that expands the visible item vocabulary exclusively through permitted training history and audits old, newly visible, and unseen target items at each task boundary.
Controlled comparisons that hold item inputs, model capacity, and training schedules fixed show near-zero aggregate differences between global and shared Out-Of-Vocabulary (OOV) policies, establishing that item-identity visibility is a protocol contract that must be declared explicitly rather than inferred from aggregate score gaps. Under this strict boundary-visible protocol, sequential fine-tuning leaves a cumulative-support gap relative to retraining on all permitted historical data.
We examine Student-State Trajectory Distillation (STTD), which matches recurrent hidden states across valid timesteps on historical probe sequences, to test whether preserving state trajectories recovers this support.
Across matched five-seed boundary evaluations, STTD shows strong stream and scoring-unit dependence: it improves ranking on the multi-skill expanded Assist2009 stream, yields no confirmed gain on Assist2012, and reverses sign on Assist2009 under single-row item-log deduplication. Mechanism diagnostics further show that reducing hidden-state drift does not guarantee improved historical prediction. Together, the protocol, matched controls, and diagnostic boundaries provide an auditable foundation for studying continual knowledge tracing under expanding item spaces.

\end{abstract}


\maketitle

\section{Introduction}

Knowledge tracing (KT) estimates the evolving knowledge state of a learner from a sequence of educational interactions \citep{corbett1994knowledge,pavlik2009performance,pardos2010modeling,saric2024twentyfive}. These estimates guide response prediction, practice recommendation, and instructional intervention. Most benchmarks assume that the exercise catalog is fixed before training begins \citep{piech2015deep,liu2022pykt,abdelrahman2023survey,shen2024survey}, yet online learning platforms continually author and release new exercises \citep{choi2020ednet}. A deployed model must therefore update learner state estimates while the item space itself grows over time.

A chronological data split alone does not specify how this growing item space is handled. Consider a new exercise that first appears on a platform during the second quarter of a school year. A benchmark can withhold all second-quarter interactions from first-quarter training while still building a single item index from the full-year log. Under that closed-vocabulary index, the new exercise already occupies a distinct, stable input code before any training interaction ever mentions it. Under a stricter deployment rule, the identity of that exercise remains unaddressable until it enters the training history, and every earlier occurrence falls back to a shared unknown code. Prior benchmark analyses confirm that preprocessing and protocol choices materially change reported conclusions \citep{liu2022pykt,badran2024label}. Evaluating continual knowledge tracing therefore requires specifying two independent protocol axes: when an interaction occurs in time and when its item identity becomes separately addressable.

\begin{figure*}[t]
    \centering
    \includegraphics[width=0.97\textwidth]{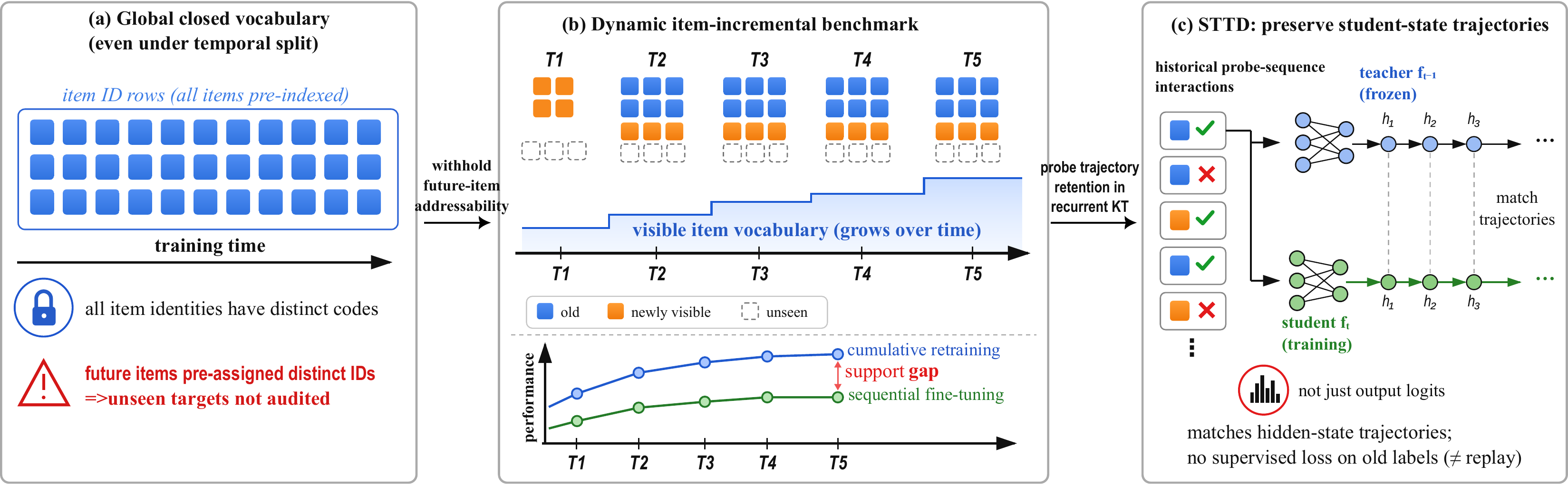}
    \caption{Overview of the dynamic item-incremental protocol and STTD. (a) A global closed vocabulary assigns every item a distinct code prior to sequential training, even under a temporal split. (b) Our strict benchmark expands direct item addressability exclusively through training history, audits old, newly visible, and unseen targets at each task boundary, and measures the cumulative-support gap between sequential fine-tuning and cumulative retraining. (c) STTD preserves recurrent hidden-state trajectories across valid timesteps on historical probe sequences without optimizing a historical response-label loss.}
    \Description{A three-panel overview contrasting a global closed vocabulary, a dynamic item-incremental benchmark with old, newly visible, and unseen item audits, and hidden-state trajectory matching with STTD.}
    \label{fig:hero}
\end{figure*}

In this paper, we formalize this distinction through a dynamic item-incremental benchmark (Figure~\ref{fig:hero}). Here, a protocol specifies four joint rules: chronological task partitioning, task-dependent vocabulary mapping, permitted historical data access, and visibility-stratified evaluation. In our strict protocol, the visible item vocabulary grows exclusively through permitted training history, while validation and test interactions cannot introduce trainable identities. At every task boundary, each scored target is audited as old, newly visible, or unseen. To separate identity visibility from representation capacity, we compare global and strict policies under matched item-level models and further vary how unavailable items are encoded at fixed capacity. Across both Assist2009 and Assist2012, these matched controls yield near-zero aggregate differences. This result establishes a sharp methodological conclusion: identity visibility must be declared as an explicit evaluation contract because aggregate accuracy alone cannot reveal whether unseen items were silently absorbed into a global index. Closest prior work studies cold-start or incremental adaptation after new items arrive \citep{wong2022incremental,wong2024architectural,guo2024cold,jung2024clst}, whereas we isolate the earlier protocol question of when identities first become addressable and how boundary evaluation slices should be audited.

Fixing the visibility contract exposes a second question: how much historical predictive support is lost when a model updates sequentially rather than retraining on all permitted past interactions? We refer to the boundary-visible AUC difference between cumulative retraining and sequential fine-tuning as the \emph{cumulative-support gap}. Continual learning methods mitigate forgetting through parameter regularization, experience replay, and distillation \citep{kirkpatrick2016overcoming,li2016learning,rebuffi2017icarl,delange2021continual,wang2023comprehensive}, yet classification benchmarks evaluate isolated inputs rather than sequence-conditioned learner trajectories. In recurrent knowledge tracing, updating parameters on recent interactions can alter how past responses map to intermediate hidden states.

We investigate whether preserving recurrent hidden-state trajectories recovers this historical support. Student-State Trajectory Distillation (STTD) freezes the model from the previous task as a teacher and matches student and teacher hidden states across valid non-padding timesteps on historical probe sequences \citep{hinton2015distilling,li2016learning,romero2015fitnets,buzzega2020dark}. Rather than presenting STTD as a universal gain across datasets, our matched boundary-visible experiments and diagnostic audits characterize where trajectory matching helps and where it breaks down. On the standard multi-skill expanded Assist2009 stream, per-timestep trajectory matching outperforms sequential fine-tuning, output-logit distillation, and matched historical-label supervision, and can be implemented without online teacher passes via boundary hidden-state caching. On Assist2012, however, the paired boundary-visible gain is indistinguishable from zero, and reducing hidden-state drift does not improve historical prediction loss. Furthermore, a scoring-unit audit on Assist2009 reveals that deduplicating multi-skill expanded rows to one test target per item log reverses the positive difference.

This work makes three contributions:
\begin{itemize}
    \item We define an auditable dynamic item-incremental KT benchmark that separates temporal interaction availability from item-identity visibility, enforcing split-before-sequencing construction, causal within-test evaluation, and boundary-level old, new, and unseen reporting.
    \item We evaluate global versus strict vocabulary policies and unavailable-item encodings under matched item-level capacity, showing near-zero aggregate differences on both Assist2009 and Assist2012 and establishing identity visibility as a declarative measurement contract rather than a single-factor explanation for large endpoint gaps.
    \item We formulate and empirically bound STTD under matched boundary evaluations, objective controls, cached-target alternatives, hidden-drift diagnostics, and a scoring-unit deduplication audit, demonstrating both the exact conditions under which trajectory preservation helps and the empirical limits of hidden-state regularization in continual KT.
\end{itemize}

\section{Related Work}

Knowledge tracing estimates the latent knowledge state of a learner from a temporally ordered sequence of interactions. Early approaches modeled learning through probabilistic state transitions and interpretable performance features \citep{corbett1994knowledge,pavlik2009performance,pardos2010modeling,saric2024twentyfive}. Deep Knowledge Tracing \citep{piech2015deep} introduced recurrent neural networks to capture sequential dependencies across interactions, establishing the hidden state as a central representation of evolving student knowledge. Subsequent studies \citep{zhang2017dynamic,pandey2019self,shin2020saint,pandey2020rkt,ghosh2020context,yin2023tracing,yeung2019deep,yeung2018addressing} developed memory-based, attention-based, relation-aware, transformer, diagnostic, item-response, and prediction-consistent formulations that improve predictive performance, stability, and interpretability. Although these advances strengthen student-state modeling, evaluations are commonly conducted within a predefined item space where identities are indexed before temporal training begins \citep{liu2022pykt,abdelrahman2023survey,shen2024survey}. Such a setting suits closed-catalog prediction, but it leaves unspecified when an exercise introduced later in a stream becomes separately addressable.

When the exercise space evolves over time, studies of cold-start, incremental, and dynamic knowledge tracing \citep{wong2022incremental,wong2024architectural,guo2024cold,jung2024clst} represent the closest lines of research. These methods investigate how a model produces accurate predictions for newly introduced or sparsely observed items by transferring information from concept annotations, item attributes, pretrained representations, related questions, or modular components. Recent work \citep{gao2025kt2,cheng2024dygkt} further examines low-resource incremental knowledge tracing through hierarchical concept priors and dynamic interaction graphs. The primary focus of these studies is adaptation after a new entity arrives with limited observations or side information. That adaptation problem is distinct from the protocol question of when an item identity first becomes directly addressable from training history alone. Under a globally constructed vocabulary, future interactions can be temporally withheld while their item identities still receive dedicated input indices. Temporal interaction availability and item-identity visibility are therefore independent dimensions, and benchmark studies \citep{liu2022pykt,badran2024label} confirm that protocol and preprocessing choices materially shape evaluation conclusions.

Measuring historical retention after item visibility is fixed connects dynamic knowledge tracing to continual learning. Continual learning methods \citep{rusu2016progressive,kirkpatrick2016overcoming,li2016learning,zenke2017synaptic,aljundi2018mas,shin2017generative,lopezpaz2017gradient,rolnick2019experience,buzzega2020dark} address forgetting through parameter regularization, architectural expansion, knowledge distillation, supervised replay, or generative replay. Standard taxonomies \citep{vandeven2019three,parisi2019continual,delange2021continual,wang2023comprehensive} distinguish task-incremental, domain-incremental, and class-incremental settings by how tasks, input distributions, and output labels evolve. In our setting, the expanding entity is an input-side item identity rather than an output class, and predictions depend on ordered learner histories rather than isolated examples. Updating a recurrent KT model on new interactions can shift how earlier responses evolve into subsequent hidden states.

Knowledge distillation provides a natural tool for examining this state-drift mechanism. Conventional distillation \citep{hinton2015distilling} matches output probabilities of a frozen teacher, and Learning without Forgetting \citep{li2016learning} applies output preservation across sequential tasks. Later approaches \citep{romero2015fitnets,buzzega2020dark} extend preservation to intermediate features or stored historical logits. Building on these ideas, STTD tests whether matching full recurrent hidden-state trajectories on historical probe sequences recovers the cumulative-support gap in continual knowledge tracing, and our controlled diagnostics delineate both the settings where trajectory preservation improves ranking and the data regimes where reducing state drift does not improve prediction.

\section{Benchmark and Problem Setup}
\label{sec:benchmark_setup}

In this paper, an evaluation protocol specifies four joint rules: temporal interaction availability, item-identity visibility, historical data access during updates, and the evaluation clock used to aggregate test metrics. Separating these rules clarifies which assumptions hold at every task boundary.

\subsection{Temporal Interaction Availability}
\label{sec:temporal_tasks}

We consider a temporally ordered interaction stream in which each record contains a learner, an item, an optional concept annotation, a binary response, and a timestamp \citep{liu2022pykt,abdelrahman2023survey}. To represent a learning platform that evolves over time, we partition the global timestamp range into $T$ consecutive equal-time tasks $\T_1,\ldots,\T_T$ ($T=5$ in our experiments). Because platform activity varies across calendar periods, consecutive equal-time blocks contain unequal numbers of interactions.

Within each task $\T_t$, records are sorted chronologically and partitioned by a fixed tail-slice policy: the earliest 80\% form the training split $\mathcal{D}^{\mathrm{tr}}_t$, the next 10\% form the validation split $\mathcal{D}^{\mathrm{val}}_t$, and the final 10\% form the test split $\mathcal{D}^{\mathrm{te}}_t$. Validation and test records are never added to training history, and past training splits are revisited only when an update strategy explicitly permits historical access.

Partitioning precedes sequence construction. Each task and split is independently grouped by learner, sorted by timestamp, and segmented into chunks of at most 200 interactions. No sequence therefore crosses a task or split boundary. During evaluation, a model predicts each valid position using only earlier positions within the same chunk. Within a test chunk, earlier test responses act as past context while current and future responses remain hidden. This causal within-test teacher-forcing protocol resets the recurrent state at every chunk boundary and prevents learner histories from leaking across splits.

\subsection{Dynamic Item Visibility and Mapping}
\label{sec:dynamic_visibility}

Temporal splitting alone does not determine when an exercise becomes individually addressable. A \emph{global closed vocabulary} assigns every item in the complete dataset a dedicated row index $\rho(q)$ before training starts, so an item appearing only in a later task already occupies a distinct code during earlier tasks. Our \emph{strict dynamic item-incremental} setting instead expands the visible vocabulary $\mathcal{V}_t$ exclusively through permitted training history up to task $t$:
\begin{equation}
        \mathcal{V}_t
        =
        \operatorname{Items}
        \left(
        \bigcup_{s=1}^{t}\mathcal{D}^{\mathrm{tr}}_s
        \right),
        \qquad
        \phi_t(q)
        =
        \begin{cases}
        \rho(q), & q\in\mathcal{V}_t,\\
        0, & q\notin\mathcal{V}_t,
        \end{cases}
\end{equation}
with $\mathcal{V}_0=\varnothing$, where index $0$ is the shared Out-Of-Vocabulary (OOV) code. Validation and test splits use the same mapping $\phi_t$ and cannot enlarge $\mathcal{V}_t$.

Both the input context and the prediction head obey $\phi_t$. At timestep $\tau$ within a learner chunk, the input interaction pair $(q_\tau, r_\tau)$ is mapped to $(\phi_t(q_\tau), r_\tau)$ before indexing the interaction embedding table, and the predicted probability for the next exercise $q_{\tau+1}$ reads the output logit row at index $\phi_t(q_{\tau+1})$. Whenever a context item or target item lies outside $\mathcal{V}_t$, its input embedding and output logit route to the shared OOV index $0$. Under the global closed-vocabulary comparator, both input and target items map directly through $\rho(q)$ at every task.

\begin{table}[t]
\centering
\scriptsize
\caption{Protocol requirements across common knowledge tracing evaluation settings and our benchmark.}
\label{tab:setting_compare}
\resizebox{\columnwidth}{!}{%
\begin{tabular}{lcccc}
\toprule
\rowcolor{tblhead}
\textbf{Setting} & \textbf{Temporal order} & \textbf{No future ID} & \textbf{Visible vocab} & \textbf{Visibility audit} \\
\midrule
Static KT split & partial & no & no & no \\
\rowcolor{tblstripe}
Cold-start KT & partial & mixed & no & no \\
Standard CL for KT & yes & mixed & mixed & no \\
\midrule
\rowcolor{tblhi}
\textbf{Ours} & \textbf{yes} & \textbf{yes} & \textbf{yes} & \textbf{yes} \\
\bottomrule
\end{tabular}%
}
\end{table}

Table~\ref{tab:setting_compare} positions this protocol relative to static, cold-start, and continual KT setups. In our matched implementation, strict and global arms allocate the same fixed parameter capacity so that model size is held constant; in the strict arm, however, preallocated rows for unavailable items cannot be addressed and receive zero identity-specific gradient prior to entering $\mathcal{V}_t$. Dynamic remapping applies solely to item identifiers. The primary DKT input path consumes item-response pairs without concept features, so the benchmark isolates dynamic item-identity visibility under an item-only input regime rather than a fully open item-and-concept setting.

\begin{figure}[t]
    \centering
    \subfloat[Visible item vocabulary growth]{\includegraphics[width=0.48\textwidth]{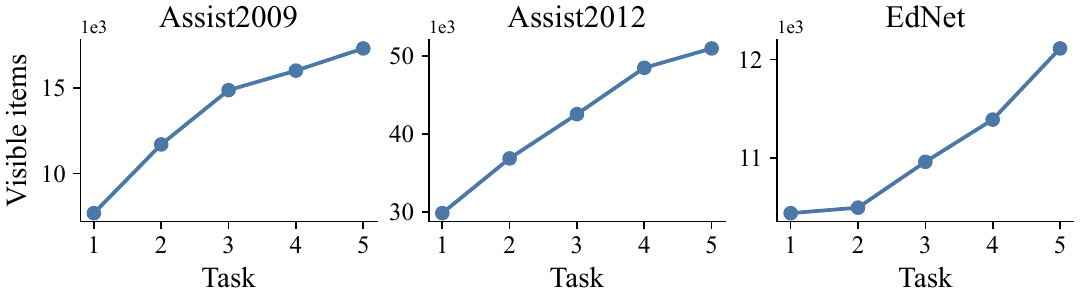}}
    \\
    \subfloat[Boundary test-slice composition]{\includegraphics[width=0.48\textwidth]{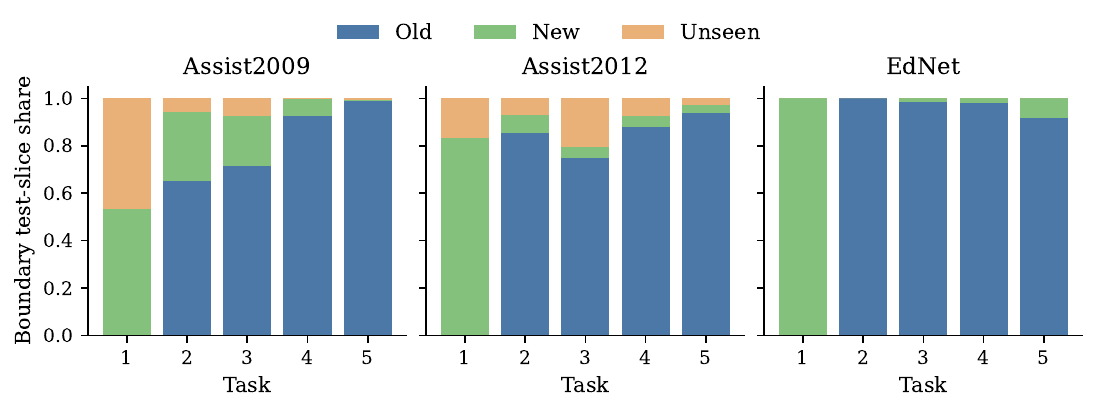}}
    \caption{Dynamic item visibility across tasks. The visible vocabulary grows strictly through training history, and the task-boundary test audit partitions targets into old, newly visible, and unseen slices.}
    \Description{Two vertically arranged panels show visible item vocabulary growth and boundary proportions of old, newly visible, and unseen test targets across five tasks on Assist2009, Assist2012, and EdNet.}
    \label{fig:visibility_growth}
\end{figure}

At each task boundary $t$, every scored test target $q$ is audited into one of three disjoint slices: \emph{old} if $q\in\mathcal{V}_{t-1}$, \emph{new} if $q\in\mathcal{V}_t\setminus\mathcal{V}_{t-1}$, and \emph{unseen} if $q\notin\mathcal{V}_t$. For task $1$, all visible items are newly visible because $\mathcal{V}_0=\varnothing$. The \emph{visible} (or seen) slice is the union of old and new targets ($\mathcal{V}_t$). To inspect early versus repeated exposure in auxiliary panel analyses, the new slice can be further split chronologically per item into New-early@$k$ (the first $k$ test occurrences, $k=3$) and New-warm@$k$ (subsequent occurrences). Figure~\ref{fig:visibility_growth} displays cumulative vocabulary growth alongside the boundary old, new, and unseen test composition across all five tasks. Appendix Algorithm~\ref{alg:dynamic_protocol} summarizes the complete lifecycle.

\subsection{Update Strategies and Evaluation Clocks}
\label{sec:update_strategies}

Once temporal availability and item visibility are fixed, the update strategy specifies which past training interactions can be revisited. We consider three reference strategies under the identical strict mapping. \textbf{Only-current training} fits a fresh model on $\mathcal{D}^{\mathrm{tr}}_t$ at each task without inheriting previous parameters or past interactions. \textbf{Sequential fine-tuning} initializes task $t$ from the parameters obtained after task $t-1$ and updates using only $\mathcal{D}^{\mathrm{tr}}_t$, serving as the lightweight incremental reference. \textbf{Cumulative retraining} trains on all permitted training data $\bigcup_{s=1}^{t}\mathcal{D}^{\mathrm{tr}}_s$, serving as a data-rich empirical reference rather than a lightweight deployment baseline or theoretical upper bound.

A critical distinction in continual evaluation is the evaluation clock. Our \textbf{primary boundary-visible metric} ($\AUC_{\mathrm{vis}}$) evaluates the boundary last-epoch checkpoint $\theta_t$ obtained after training on task $t$ strictly on the training-visible test targets ($q \in \mathcal{V}_t$) of $\mathcal{D}^{\mathrm{te}}_t$, and averages the resulting task AUCs with equal weight across $t=1,\ldots,T$. Evaluating at the task boundary prevents later vocabularies from retroactively turning unseen targets into visible ones. Alongside $\AUC_{\mathrm{vis}}$, we report the corresponding boundary Old, New, and Unseen slice AUCs and visible Negative Log-Likelihood (NLL) in the primary table.

We define the \emph{cumulative-support gap} between cumulative retraining and sequential fine-tuning as $\AUC_{\mathrm{vis}}(\cum) - \AUC_{\mathrm{vis}}(\seq)$. When this gap is positive, gap closure for an incremental method $m$ is defined as
\begin{equation}
    \mathrm{closure}(m)
    =
    \frac{
    \AUC(m) - \AUC(\seq)
    }{
    \AUC(\cum) - \AUC(\seq)
    },
    \label{eq:closure}
\end{equation}
which equals $0$ for sequential fine-tuning, $1$ when matching cumulative retraining, and exceeds $1$ if $m$ outperforms the cumulative reference.

In auxiliary cross-stream, backbone, continual-learning baseline, and sensitivity families, we also report \emph{final-model task-macro AUC} (evaluating the final checkpoint $\theta_T$ across all five test tasks with equal task weight) and sample-weighted \emph{overall AUC}, together with NLL, Brier score, and 15-bin Expected Calibration Error (ECE) \citep{brier1950verification,guo2017calibration}. Because boundary-visible evaluation and final-model evaluation answer different questions, every table explicitly declares its evaluation clock and training family, and values are never subtracted across clocks or families.

\section{Student-State Trajectory Distillation}
\label{sec:sttd}

Sequential fine-tuning updates model parameters solely on current-task interactions, which can alter how earlier learner histories map to recurrent hidden states. Student-State Trajectory Distillation (STTD) probes whether constraining this hidden-state drift recovers historical predictive support \citep{hinton2015distilling,li2016learning,romero2015fitnets}. After task $t-1$ completes, the boundary model is frozen as a teacher $f_{t-1}^{\tea}$. A deterministic probe pool $\Probe_{t-1}$ is sampled without replacement from permitted historical training sequences through task $t-1$. During each optimizer step on task $t$, the student $f_t^{\stu}$ processes a current-task training batch together with one cyclic auxiliary probe batch $\mathcal{B} \subseteq \Probe_{t-1}$. Before both teacher and student forward passes, every probe sequence is remapped through the vocabulary $\phi_t$ visible at task $t$.

Let $h_{\tau}^{\tea}(x), h_{\tau}^{\stu}(x) \in \mathbb{R}^{d}$ denote the $d$-dimensional recurrent hidden representations after valid timestep $\tau$ of probe sequence $x$ (taken after output dropout in the student path), and let $m_\tau(x) \in \{0,1\}$ indicate a valid non-padding output position. Matching the actual implementation, the hidden-state trajectory loss averages the squared coordinate discrepancy globally across all valid timesteps and hidden coordinates in the probe batch:
\begin{equation}
    \Loss_{\mathrm{traj}}(\mathcal{B})
    =
    \frac{1}{d \sum_{x \in \mathcal{B}}\sum_{\tau} m_\tau(x)}
    \sum_{x \in \mathcal{B}}\sum_{\tau} m_\tau(x)
    \left\|h_{\tau}^{\stu}(x)-h_{\tau}^{\tea}(x)\right\|_2^2 .
    \label{eq:hidden_loss}
\end{equation}
Global token-and-coordinate averaging weights valid timesteps uniformly across sequences of varying length. This objective matches absolute hidden states at observed positions; it does not directly match state increments $h_\tau - h_{\tau-1}$, the recurrent transition map, or its Jacobian.

For optional output distillation, the student matches temperature-scaled teacher probabilities on the same valid probe positions. Let $p^{\stu}$ and $p^{\tea}$ denote predicted response probabilities, let $T>0$ be a temperature, and define $\tilde p = \sigma(\mathrm{logit}(p)/T)$. The valid-position logit distillation loss is
\begin{equation}
\begin{aligned}
    \Loss_{\mathrm{logit}}(\mathcal{B}) = & \\
    \frac{T^{2}}{\sum_{x\in\mathcal{B}}\sum_{\tau}m_\tau(x)} &
    \sum_{x\in\mathcal{B}}\sum_{\tau}m_\tau(x)
    \mathrm{BCE}\!\left(\tilde p_\tau^{\stu}(x),\tilde p_\tau^{\tea}(x)\right).
\end{aligned}
\label{eq:logit_loss}
\end{equation}
The full training objective on task $t$ combines supervised current-task prediction with the auxiliary probe losses:
\begin{equation}
    \Loss_t = \Loss_{\mathrm{sup}}(\mathcal{D}^{\mathrm{tr}}_t)
    + \lambda_{\mathrm{traj}}\Loss_{\mathrm{traj}}(\mathcal{B})
    + \lambda_{\mathrm{logit}}\Loss_{\mathrm{logit}}(\mathcal{B}) .
    \label{eq:sttd_objective}
\end{equation}
Our primary hidden-only configuration fixes $\lambda_{\mathrm{traj}}=0.5$ and $\lambda_{\mathrm{logit}}=0$ in advance, without tuning against sensitivity sweeps. Although probe sequences contain historical item-response inputs, hidden-only STTD does not optimize a supervised loss on historical response labels.

Because the teacher $f_{t-1}^{\tea}$ is frozen throughout task $t$ and every probe in $\Probe_{t-1}$ is remapped once under $\phi_t$, the teacher hidden trajectories can also be precomputed once at each task boundary and read from a working cache during task-$t$ training. This \emph{boundary hidden-state caching} produces exact mathematical equivalence to online teacher evaluation while eliminating repeated online teacher forward passes. Note that both online STTD and its cached form retain historical probe sequences and auxiliary teacher outputs, so neither variant is replay-free.

To isolate which component of Equation~\eqref{eq:hidden_loss} drives observed differences, we evaluate a family of controlled objectives sharing the identical probe pool, cyclic schedule, valid-token budget, and optimizer opportunities: final-state matching (last valid timestep only), sparse matching (every fourth valid timestep), state-delta matching (adjacent hidden increments without crossing padding or chunk boundaries), state-plus-delta matching, and matched historical-label supervision (replacing trajectory matching with supervised binary cross-entropy on probe responses).

STTD targets architectures that maintain an explicit single-vector recurrent state. In addition to DKT \citep{piech2015deep}, we evaluate DKT+ \citep{yeung2018addressing} (same recurrent state with prediction-consistency regularizers) and qDKT (a single-layer DKT reimplementation with a wider hidden state used as an implementation and capacity check). Non-recurrent memory and attention architectures (DeepIRT, DKVMN, and DTransformer) serve as architectural boundary studies rather than targets for direct hidden-vector matching.

\section{Experiments}
\label{sec:experiments}

We evaluate the dynamic item-incremental benchmark and STTD on Assist2009, Assist2012, and EdNet \citep{pardos2010modeling,liu2022pykt,choi2020ednet}. Unless noted otherwise, all comparisons use five paired optimization seeds on a fixed chronological split, Adam with learning rate $3\times10^{-4}$, gradient clipping $1.0$, five epochs per task, maximum sequence length $200$, and boundary last-epoch checkpoints. Because memory footprints and historical control suites differ across experiments, distinct training families are reported separately and never pooled: the primary boundary-visible family uses batch size $64$ on both Assist2009 and Assist2012; the policy-bridge and fixed-capacity identity controls use batch size $128$ on Assist2009 and batch size $8$ on Assist2012; auxiliary final-model comparisons cover Assist2012 continual-learning baselines (batch size $16$), Assist2012 low-memory replay (batch size $8$), Assist2009 objective and sensitivity sweeps (batch size $128$), and the controlled EdNet suite (batch size $128$). Appendix Table~\ref{tab:configuration} lists the complete settings.

\subsection{Auditable Protocol Choice}
\label{sec:protocol_result}

\begin{table*}[t]
\centering
\small
\caption{Matched item-level policy bridge between global closed-vocabulary and strict dynamic shared-OOV evaluation for sequential fine-tuning (five paired seeds, boundary last-epoch checkpoint). Both arms share the same item-identifier input space, model capacity, temporal split, and optimizer budget within each dataset. Paired strict-minus-global 95\% $t$-intervals cross zero on both streams.}
\label{tab:policy_bridge}
\resizebox{\textwidth}{!}{%
\begin{tabular}{lcccc}
\toprule
\rowcolor{tblhead}
\textbf{Dataset (family)} & \textbf{Global visible AUC [95\% CI]} & \textbf{Strict visible AUC [95\% CI]} & \textbf{Paired $\Delta$ visible AUC [95\% CI]} & \textbf{Paired $\Delta$ all-target AUC [95\% CI]} \\
\midrule
Assist2009 (batch 128) & 0.64179 [0.63835, 0.64523] & 0.64148 [0.63833, 0.64463] & -0.00031 [-0.00145, +0.00084] & -0.00012 [-0.01915, +0.01892] \\
\rowcolor{tblstripe}
Assist2012 (batch 8) & 0.64919 [0.64855, 0.64982] & 0.64909 [0.64850, 0.64967] & -0.00010 [-0.00080, +0.00060] & -0.00103 [-0.00585, +0.00379] \\
\bottomrule
\end{tabular}%
}
\end{table*}

\begin{figure*}[t]
    \centering
    \includegraphics[width=0.75\textwidth]{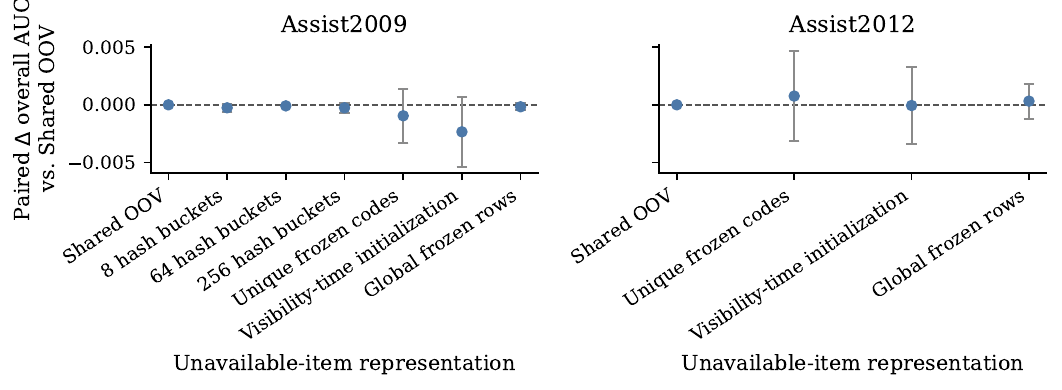}
    \caption{Fixed-capacity identity controls for sequential fine-tuning (final-model evaluation; Assist2009 uses batch size 128 and Assist2012 uses batch size 8). Points show paired overall-AUC differences relative to Shared OOV, and error bars show standard deviation over five paired seeds. Hash and unique-code conditions use unavailable raw identities for diagnosis and are not strict no-future-identity protocols.}
    \Description{Two error-bar panels show paired overall-AUC differences relative to Shared OOV for fixed-capacity unavailable-item representations on Assist2009 and Assist2012.}
    \label{fig:round3_identity_capacity}
\end{figure*}

Matched item-level controls show that switching between a global closed vocabulary and a strict Shared-OOV mapping produces near-zero aggregate AUC differences when input features, model capacity, and training schedules are held fixed. Table~\ref{tab:policy_bridge} reports the five-seed policy bridge under the identical item-level DKT architecture and boundary-visible evaluation clock. The paired strict-minus-global visible-AUC difference is $-0.00031$ ($95\%$ CI $[-0.00145,\allowbreak +0.00084]$) on Assist2009 and $-0.00010$ ($95\%$ CI $[-0.00080,\allowbreak +0.00060]$) on Assist2012, with both intervals crossing zero. All-target boundary differences likewise cross zero on both streams.

Varying how unavailable items are encoded at fixed parameter capacity yields the same pattern. Figure~\ref{fig:round3_identity_capacity} and Appendix Table~\ref{tab:round3_identity_capacity} compare Shared OOV against deterministic hash buckets, unique frozen codes, visibility-time initialization, and globally addressable frozen rows under identical temporal splits and optimization seeds. Every paired overall-AUC difference relative to Shared OOV remains within $0.0024$ on Assist2009 and within $0.0008$ on Assist2012.

Together, Table~\ref{tab:policy_bridge} and Figure~\ref{fig:round3_identity_capacity} establish the exact role of item-identity visibility. Although aggregate accuracy barely moves in an item-only recurrent model, the two evaluation clocks measure fundamentally different item populations: Appendix Table~\ref{tab:task_unseen_counts} shows that $3{,}086$ of $44{,}620$ scored targets ($6.92\%$) on Assist2009 and $30{,}318$ of $249{,}035$ targets ($12.17\%$) on Assist2012 are genuinely unseen at their task boundaries, whereas retroactive final-vocabulary evaluation shrinks those counts to $225$ ($0.50\%$) and $10{,}385$ ($4.17\%$). Identity visibility must therefore be declared explicitly as an auditable protocol contract rather than inferred from aggregate score gaps.

\subsection{Boundary-Visible Support Gap and STTD}
\label{sec:support_gap}

\begin{table*}[t]
\centering
\small
\caption{Primary boundary-visible DKT evaluation under the strict dynamic item-incremental protocol (batch size 64, five tasks, five epochs per task, boundary last-epoch checkpoint, five paired seeds). Visible AUC averages task-boundary AUC over training-visible targets ($\mathcal{V}_t$) with equal task weight; Old, New, and Unseen report the corresponding boundary slices. Paired $\Delta$Seq reports the seed-wise difference in Visible AUC relative to sequential fine-tuning with a 95\% $t$-interval. Assist2009 uses the standard multi-skill interaction table here; Table~\ref{tab:scoring_unit_audit} audits single-row item-log deduplication. Bold marks the highest Visible AUC per dataset.}
\label{tab:primary_boundary}
\resizebox{\textwidth}{!}{%
\begin{tabular}{llcccccc}
\toprule
\rowcolor{tblhead}
\textbf{Dataset} & \textbf{Method} & \textbf{Visible AUC [95\% CI]} & \textbf{Old AUC} & \textbf{New AUC} & \textbf{Unseen AUC [95\% CI]} & \textbf{Visible NLL} & \textbf{Paired $\Delta$Seq [95\% CI]} \\
\midrule
\multirow{3}{*}{\textbf{Assist2009}} & Sequential FT & 0.66874 [0.66437, 0.67310] & 0.67800 & 0.67480 & 0.5176 [0.4102, 0.6251] & 0.61365 & -- \\
 & \cellcolor{tblhi}Hidden-only STTD & \cellcolor{tblhi}\textbf{0.68910 [0.68495, 0.69325]} & \cellcolor{tblhi}0.70323 & \cellcolor{tblhi}0.70363 & \cellcolor{tblhi}0.5389 [0.4500, 0.6277] & \cellcolor{tblhi}0.59888 & \cellcolor{tblhi}+0.02036 [+0.01782, +0.02291] \\
 & Cumulative & 0.68507 [0.68037, 0.68977] & 0.69913 & 0.67063 & 0.5469 [0.5012, 0.5925] & 0.59606 & +0.01633 [+0.01280, +0.01987] \\
\midrule
\multirow{3}{*}{\textbf{Assist2012}} & Sequential FT & 0.65233 [0.65174, 0.65292] & 0.65876 & 0.63050 & 0.5125 [0.4294, 0.5956] & 0.61527 & -- \\
 & \cellcolor{tblhi}Hidden-only STTD & \cellcolor{tblhi}0.65158 [0.65024, 0.65293] & \cellcolor{tblhi}0.65780 & \cellcolor{tblhi}0.63076 & \cellcolor{tblhi}0.5158 [0.4399, 0.5917] & \cellcolor{tblhi}0.61938 & \cellcolor{tblhi}-0.00075 [-0.00167, +0.00018] \\
 & Cumulative & \textbf{0.65748 [0.65720, 0.65776]} & 0.66592 & 0.62852 & 0.5253 [0.5013, 0.5493] & 0.60648 & +0.00515 [+0.00476, +0.00554] \\
\bottomrule
\end{tabular}%
}
\end{table*}

Table~\ref{tab:primary_boundary} presents the primary five-seed boundary-visible comparison under the strict dynamic item-incremental protocol with unified batch size $64$. Automated sequence audits confirm zero cross-split raw-record overlap and zero within-learner temporal-order violations on both datasets (Appendix Table~\ref{tab:round3_sequence_causality}).

Under this boundary-visible contract, sequential fine-tuning leaves a measurable cumulative-support gap on both streams, while the effectiveness of STTD is strongly stream-dependent. On the standard multi-skill Assist2009 interaction stream, cumulative retraining exceeds sequential fine-tuning by $+0.01633$ Visible AUC ($95\%$ CI $[+0.01280,\allowbreak +0.01987]$), and Hidden-only STTD reaches $0.68910$ ($+0.02036$ over sequential fine-tuning, $95\%$ CI $[+0.01782,\allowbreak +0.02291]$), improving both Old ($0.67800$ to $0.70323$) and New ($0.67480$ to $0.70363$) slices while lowering Visible NLL ($0.61365$ to $0.59888$). On Assist2012, cumulative retraining still outperforms sequential fine-tuning by $+0.00515$ ($95\%$ CI $[+0.00476,\allowbreak +0.00554]$), driven primarily by Old-item retention ($0.65876$ to $0.66592$), whereas Hidden-only STTD shows no confirmed gain ($-0.00075$, $95\%$ CI $[-0.00167,\allowbreak +0.00018]$) and increases Visible NLL from $0.61527$ to $0.61938$.

Reporting the Unseen slice directly in Table~\ref{tab:primary_boundary} clarifies why unseen items must remain separate from visible-item adaptation. Across all three strategies on both datasets, Unseen AUC remains near chance ($0.5125$ to $0.5469$) with wide confidence intervals, reflecting the absence of item-specific training representations or content features for identities mapped to the shared OOV code.

\subsection{Scoring-Unit Sensitivity, Mechanism Diagnostics, and Objective Controls}
\label{sec:sttd_results}

\begin{table*}[t]
\centering
\small
\caption{Scoring-unit sensitivity audit on Assist2009 using saved predictions from the primary batch-64 five-seed runs (no retraining). The standard Assist2009 interaction table expands multi-skill items across multiple rows sharing an order identifier (459,208 rows from 283,105 item logs). Retaining only the earliest test row per (learner, item, order) reverses the boundary-visible STTD-minus-sequential difference in all five seeds.}
\label{tab:scoring_unit_audit}
\resizebox{\textwidth}{!}{%
\begin{tabular}{lrcccc}
\toprule
\rowcolor{tblhead}
\textbf{Evaluation target mask} & \textbf{Targets} & \textbf{Sequential FT [95\% CI]} & \textbf{Hidden-only STTD [95\% CI]} & \textbf{Cumulative [95\% CI]} & \textbf{Paired STTD $-$ Seq [95\% CI]} \\
\midrule
Full expanded test rows & 41,534 & 0.66874 [0.66437, 0.67310] & 0.68910 [0.68495, 0.69325] & 0.68507 [0.68037, 0.68977] & +0.02036 [+0.01782, +0.02291] \\
\rowcolor{tblwarn}
\textbf{First-row item-log mask} & 25,868 & 0.60427 [0.59909, 0.60946] & 0.60208 [0.59693, 0.60724] & 0.60722 [0.60283, 0.61160] & \textbf{-0.00219 [-0.00421, -0.00017]} \\
\bottomrule
\end{tabular}%
}
\end{table*}

\textbf{Scoring-unit sensitivity on Assist2009.}
To understand why STTD succeeds strongly on Assist2009 but not on Assist2012, we audited the underlying event structure of both datasets. The standard Assist2009 continuous interaction table contains $459{,}208$ rows generated from $283{,}105$ original item logs because multi-skill exercises are expanded into multiple rows sharing an order identifier; Assist2012 ($2{,}658{,}403$ rows) contains no corresponding multi-skill key duplication. Table~\ref{tab:scoring_unit_audit} evaluates the saved primary batch-64 predictions on Assist2009 after masking test targets to retain only the earliest row per learner, item, and order identifier (reducing visible targets from $41{,}534$ to $25{,}868$ without retraining). Under this single-row item-log mask, Visible AUC drops across all three arms ($0.60427$ for sequential fine-tuning, $0.60208$ for STTD, and $0.60722$ for cumulative retraining), and the paired STTD-minus-sequential difference reverses from $+0.02036$ to $-0.00219$ ($95\%$ CI $[-0.00421,\allowbreak -0.00017]$), turning negative in all five seeds. Because training splits still contain expanded rows, this audit is a post-hoc test-side sensitivity check rather than a fully deduplicated re-split and retrain. Nevertheless, it demonstrates that the positive Assist2009 STTD gain in Table~\ref{tab:primary_boundary} depends on the multi-skill row-expanded scoring unit and does not establish a general gain on independent item-attempt events.

\begin{table*}[t]
\centering
\small
\caption{Mechanism and probability-quality diagnostics for Hidden-only STTD minus sequential fine-tuning (batch size 64, five paired seeds, 95\% $t$-intervals). Historical audit sequences are excluded from the auxiliary probe pool while belonging to permitted training history. Negative values favor STTD. On Assist2012 (highlighted), STTD reduces hidden-state drift and output probability shift without improving historical or boundary-visible NLL.}
\label{tab:hidden_drift_diagnostics}
\resizebox{\textwidth}{!}{%
\begin{tabular}{lccccc}
\toprule
\rowcolor{tblhead}
\textbf{Dataset} & \textbf{$\Delta$Hidden drift} & \textbf{$\Delta$Prob.\ MSE} & \textbf{$\Delta$Historical NLL shift} & \textbf{$\Delta$Visible raw NLL} & \textbf{$\Delta$Visible cal.\ NLL} \\
\midrule
\textbf{Assist2009} & -2.3050 [-2.8956, -1.7144] & -0.0120 [-0.0132, -0.0107] & -0.0310 [-0.0331, -0.0289] & -0.0148 [-0.0178, -0.0117] & -0.0202 [-0.0227, -0.0177] \\
\rowcolor{tblwarn}
\textbf{Assist2012} & -0.4166 [-0.4499, -0.3832] & -0.0021 [-0.0028, -0.0013] & +0.0021 [+0.0010, +0.0031] & +0.0041 [+0.0026, +0.0056] & +0.0014 [+0.0007, +0.0021] \\
\bottomrule
\end{tabular}%
}
\end{table*}

\textbf{Hidden-state drift and historical-access diagnostics.}
Table~\ref{tab:hidden_drift_diagnostics} probes whether reducing hidden-state drift suffices to preserve historical prediction quality, using historical training sequences excluded from every auxiliary probe pool. On Assist2009, STTD reduces both hidden-state drift ($-2.3050$) and output probability MSE ($-0.0120$), accompanied by lower historical NLL shift ($-0.0310$) and lower visible NLL before and after validation temperature scaling ($-0.0148$ raw, $-0.0202$ calibrated). On Assist2012, STTD likewise reduces hidden-state drift ($-0.4166$) and probability MSE ($-0.0021$), yet historical NLL shift worsens ($+0.0021$) and both raw ($+0.0041$) and calibrated ($+0.0014$) visible NLL degrade. Reducing hidden-state distance is therefore a mechanism-consistent effect of trajectory matching, but not a sufficient condition for better historical predictions.

Appendix Table~\ref{tab:history_fork_control} further isolates whether historical-access gains stem merely from extra optimization steps. Starting from identical sequential fine-tuning anchors with fresh optimizer state at boundaries $2$ and $4$ on Assist2009, taking additional optimizer steps on current-task data alone degrades Visible AUC by $-0.01230$ ($95\%$ CI $[-0.01588,\allowbreak -0.00873]$) and worsens NLL by $+0.03207$, whereas revisiting permitted historical interactions improves Visible AUC by $+0.01711$ ($95\%$ CI $[+0.01502,\allowbreak +0.01919]$) under the short budget and $+0.05496$ under the longer budget.

\begin{table*}[t]
\centering
\small
\caption{Fixed-recipe boundary-visible comparison on Assist2009 (batch size 64, boundary last-epoch checkpoint, five paired seeds). Differences are reported as method minus online Hidden-only STTD with 95\% $t$-intervals. Calibrated NLL fits a scalar temperature on current-task validation targets at each boundary. Teacher forwards list online auxiliary passes and boundary capture passes; target cache lists peak working cache or reservoir target bytes (excluding stored raw sequences and model weights).}
\label{tab:a09_boundary_comparisons}
\resizebox{\textwidth}{!}{%
\begin{tabular}{lcccccc}
\toprule
\rowcolor{tblhead}
\textbf{Method} & \textbf{Visible AUC [95\% CI]} & \textbf{$\Delta$AUC vs.\ STTD} & \textbf{$\Delta$Raw NLL} & \textbf{$\Delta$Cal.\ NLL} & \textbf{Teacher fwd (on / cap)} & \textbf{Target cache (MiB)} \\
\midrule
\rowcolor{tblhi}
Hidden-only STTD (online teacher) & 0.68910 [0.68495, 0.69325] & reference & reference & reference & 445 / 0 & 0.00 \\
\rowcolor{tblhi}
Boundary hidden cache (same probes) & 0.68910 [0.68495, 0.69325] & +0.00000 [+0.00000, +0.00000] & +0.0000 [+0.0000, +0.0000] & +0.0000 [+0.0000, +0.0000] & 0 / 32 & 75.91 \\
Boundary logit cache (same probes) & 0.67829 [0.67382, 0.68277] & -0.01080 [-0.01211, -0.00949] & +0.0077 [+0.0063, +0.0092] & +0.0118 [+0.0094, +0.0142] & 0 / 32 & 0.10 \\
\rowcolor{tblstripe}
Matched historical labels (same probes) & 0.68079 [0.67828, 0.68331] & -0.00830 [-0.01140, -0.00521] & +0.0036 [+0.0007, +0.0065] & +0.0089 [+0.0056, +0.0122] & 0 / 0 & 0.00 \\
\midrule
\rowcolor{tblstripe}
Historical feature replay (reservoir) & 0.68643 [0.68135, 0.69150] & -0.00267 [-0.00557, +0.00022] & +0.0016 [+0.0002, +0.0030] & +0.0029 [+0.0002, +0.0056] & 0 / 105 & 82.93 \\
\rowcolor{tblstripe}
Historical DER (reservoir) & 0.67862 [0.67522, 0.68202] & -0.01047 [-0.01135, -0.00960] & +0.0078 [+0.0066, +0.0089] & +0.0108 [+0.0084, +0.0133] & 0 / 105 & 7.40 \\
Sequential FT & 0.66874 [0.66437, 0.67310] & -0.02036 [-0.02291, -0.01782] & +0.0148 [+0.0117, +0.0178] & +0.0202 [+0.0177, +0.0227] & 0 / 0 & 0.00 \\
\bottomrule
\end{tabular}%
}
\end{table*}

\textbf{Matched boundary comparators and objective controls.}
On the expanded Assist2009 stream where trajectory matching produces a clear signal, Table~\ref{tab:a09_boundary_comparisons} compares STTD against fixed-recipe alternatives under identical batch-64 boundary-visible evaluation. First, precomputing teacher hidden states at each task boundary (boundary hidden cache) reproduces online STTD exactly ($\Delta\mathrm{AUC}=0.00000$, $\Delta\mathrm{NLL}=0.0000$), replacing $445$ online teacher forwards per run with $32$ capture passes and a $75.91$\,MiB working target cache. Second, using the identical probe pool, boundary logit caching ($-0.01080$) and matched historical-label supervision ($-0.00830$) trail hidden-state matching in Visible AUC and in both raw and calibrated NLL. Third, reservoir-based historical DER trails by $-0.01047$, whereas historical feature replay remains competitive on Visible AUC ($-0.00267$, $95\%$ CI $[-0.00557,\allowbreak +0.00022]$ crossing zero) while incurring worse raw ($+0.0016$) and calibrated ($+0.0029$) NLL and a larger target cache ($82.93$\,MiB). Note that reservoir arms draw from a distinct historical pool, so these numbers characterize a fixed-recipe system trade-off rather than a single-factor objective ablation.

\begin{table*}[t]
\centering
\small
\caption{Assist2009 objective-family control under the strict Shared-OOV protocol (batch size 128, final-model evaluation over five paired seeds). Each auxiliary objective uses the same historical probe schedule and valid-token budget. Paired differences are relative to all-step hidden-state trajectory matching. Bold identifies this reference target, and underline marks the highest observed Overall and Final-model macro AUC.}
\label{tab:round3_objective_family}
\resizebox{\textwidth}{!}{%
\begin{tabular}{lccccccc}
\toprule
\rowcolor{tblhead}
\textbf{Objective} & \textbf{Overall AUC} & \textbf{Final-model macro AUC} & \textbf{NLL} & \textbf{ECE} & \textbf{$\Delta$Overall} & \textbf{Probe tokens} & \textbf{Student/teacher forwards} \\
\midrule
Sequential FT & 0.73377 $\pm$ 0.00366 & 0.70284 $\pm$ 0.00306 & 0.55131 & 0.09115 & -0.03596 $\pm$ 0.00637 & 0 & 0/0 \\
\rowcolor{tblhi}
All-step trajectory & \textbf{0.76973 $\pm$ 0.00399} & \textbf{0.73406 $\pm$ 0.00421} & 0.53155 & 0.11882 & \textbf{+0.00000 $\pm$ 0.00000} & 617,498 & 225/225 \\
Final state only & 0.76496 $\pm$ 0.00444 & 0.72966 $\pm$ 0.00477 & 0.53087 & 0.11203 & -0.00477 $\pm$ 0.00304 & 617,498 & 225/225 \\
\rowcolor{tblstripe}
Sparse trajectory & \underline{0.77027 $\pm$ 0.00280} & \underline{0.73449 $\pm$ 0.00241} & 0.53143 & 0.11951 & +0.00055 $\pm$ 0.00443 & 617,498 & 225/225 \\
State delta only & 0.75233 $\pm$ 0.00224 & 0.71792 $\pm$ 0.00257 & 0.53359 & 0.09797 & -0.01739 $\pm$ 0.00422 & 617,498 & 225/225 \\
\rowcolor{tblstripe}
State + delta & 0.76192 $\pm$ 0.00326 & 0.72697 $\pm$ 0.00386 & 0.52887 & 0.10527 & -0.00781 $\pm$ 0.00376 & 617,498 & 225/225 \\
Matched historical labels & 0.75394 $\pm$ 0.00354 & 0.72117 $\pm$ 0.00293 & 0.53224 & 0.08505 & -0.01579 $\pm$ 0.00332 & 617,498 & 225/0 \\
\bottomrule
\end{tabular}%
}
\end{table*}

To isolate the loss target itself under an identical probe schedule, valid-token budget, and update schedule, Table~\ref{tab:round3_objective_family} reports the five-seed Assist2009 objective-family control (batch size $128$, final-model evaluation). All-step trajectory matching improves overall AUC by $0.036$ over sequential fine-tuning. Sparse matching is statistically close ($+0.00055 \pm 0.00443$), whereas final-state matching ($-0.00477$), state-delta matching ($-0.01739$), and state-plus-delta matching ($-0.00781$) all drop lower. Matched historical-label supervision remains $0.01579$ below all-step trajectory matching on overall AUC while achieving lower ECE ($0.08505$ vs.\ $0.11882$), separating ranking preservation from probability calibration. Appendix Table~\ref{tab:round3_probe_accounting} verifies that adding an unused frozen-teacher forward pass equalizes forward counts without altering predictions.

\subsection{Cross-Stream, Backbone, and Continual-Learning Baselines}
\label{sec:boundaries}

\begin{table*}[t]
\centering
\small
\caption{Assist2012 continual-learning baselines under the strict protocol, evaluated with final-model task-macro AUC over all test targets (five paired seeds). Training families are reported in separate panels so that each paired difference $\Delta$AUC compares methods sharing the same batch size and optimization schedule. Top panel: batch-16 baseline family (bootstrap 95\% interval for $\Delta$AUC vs.\ batch-16 sequential fine-tuning). Bottom panel: low-memory batch-8 family ($t$-based 95\% interval vs.\ batch-8 sequential fine-tuning). Bold marks the highest AUC within each panel.}
\label{tab:assist2012_baselines}
\begin{tabular}{lccc}
\toprule
\rowcolor{tblhead}
\textbf{Method} & \textbf{Final-model AUC} & \textbf{Overall NLL} & \textbf{Paired $\Delta$AUC vs.\ same-family Seq} \\
\midrule
\rowcolor{tblsub}
\multicolumn{4}{l}{\textbf{\emph{Batch-16 baseline family}}} \\
Sequential FT & 0.66453 & 0.61660 & -- \\
\rowcolor{tblstripe}
EWC & 0.66336 & 0.61752 & -0.00117 [-0.00239, +0.00020] \\
LwF & 0.66323 & 0.59531 & -0.00130 [-0.00232, -0.00019] \\
\rowcolor{tblstripe}
SI & 0.66475 & 0.60376 & +0.00022 [-0.00155, +0.00185] \\
MAS & 0.66454 & 0.61397 & +0.00001 [-0.00143, +0.00146] \\
\rowcolor{tblhi}
Hidden-only STTD & 0.66632 & 0.62236 & +0.00179 [+0.00087, +0.00262] \\
Cumulative & \textbf{0.67418} & 0.61062 & +0.00965 [+0.00826, +0.01103] \\
\midrule
\rowcolor{tblsub}
\multicolumn{4}{l}{\textbf{\emph{Low-memory batch-8 family (500-sequence buffer, 8 replay slots/batch)}}} \\
Sequential FT (batch 8) & \textbf{0.65746} & 0.63478 & -- \\
\rowcolor{tblwarn}
Reservoir replay (batch 8) & 0.65201 & 0.68362 & -0.00545 [-0.00780, -0.00310] \\
\bottomrule
\end{tabular}
\end{table*}

Table~\ref{tab:assist2012_baselines} places STTD alongside established continual-learning baselines on Assist2012 under final-model task-macro evaluation, strictly separating training families by batch size. Within the batch-16 baseline family, EWC \citep{kirkpatrick2016overcoming} ($-0.00117$) and LwF \citep{li2016learning} ($-0.00130$) fall slightly below sequential fine-tuning, SI \citep{zenke2017synaptic} ($+0.00022$) and MAS \citep{aljundi2018mas} ($+0.00001$) remain near zero, and Hidden-only STTD yields only a tiny positive shift ($+0.00179$) compared with cumulative retraining ($+0.00965$). Within the separate low-memory batch-8 family, injecting eight reservoir replay slots per batch reduces final-model AUC by $-0.00545$ ($95\%$ CI $[-0.00780,\allowbreak -0.00310]$) relative to batch-8 sequential fine-tuning while increasing NLL, wall time, and memory (Appendix Tables~\ref{tab:assist2012_lowmem_replay} and~\ref{tab:assist2012_lowmem_resource}). None of the lightweight continual-learning baselines yields a strong, consistent improvement on Assist2012.

\begin{table}[t]
\centering
\small
\caption{Assist2009 recurrent-state scope under the strict protocol (final-model evaluation over three seeds). Values are final-model task-macro AUC $\pm$ sample standard deviation over three seeds. Bold indicates the best value and underline marks the second best per configuration. Closure is defined in \S\ref{sec:benchmark_setup}.}
\label{tab:recurrent_scope}
\resizebox{\columnwidth}{!}{%
\begin{tabular}{lcccc}
\toprule
\rowcolor{tblhead}
\textbf{Recurrent configuration} & \textbf{Sequential FT} & \textbf{Cumulative} & \textbf{Hidden-only STTD} & \textbf{Closure} \\
\midrule
DKT+ & 0.7137 $\pm$ 0.0030 & \underline{0.7393 $\pm$ 0.0019} & \textbf{0.7483 $\pm$ 0.0006} & \textbf{1.35} \\
\rowcolor{tblstripe}
qDKT$^{\dagger}$ & 0.7269 $\pm$ 0.0033 & \textbf{0.7593 $\pm$ 0.0025} & \underline{0.7562 $\pm$ 0.0013} & 0.91 \\
\bottomrule
\end{tabular}%
}
\vspace{1mm}
\parbox{0.98\columnwidth}{\footnotesize $^{\dagger}$qDKT uses the same DKT transition structure with a wider hidden state.}
\end{table}

Additional architectural and stream boundaries are summarized in Table~\ref{tab:recurrent_scope} and the appendix. On Assist2009 under final-model evaluation over three seeds, Hidden-only STTD exceeds cumulative retraining on DKT+ (closure $1.35$) and closes $91\%$ of the gap on wider-state qDKT. Because cumulative retraining is an empirical data-rich reference rather than a theoretical upper bound and this check uses three seeds on the expanded Assist2009 stream, closure above $1$ is arithmetically valid but does not establish broad cross-backbone generalization. Across non-recurrent architectures (Appendix Table~\ref{tab:backbone_boundary}), the sequential-versus-cumulative direction itself varies by backbone and dataset: DKVMN retains a positive cumulative gap on all three streams, DeepIRT reverses on EdNet, and DTransformer reverses on Assist2009. On DKVMN (Appendix Table~\ref{tab:dkvmn_boundary}), a replay-like comparator outperforms hidden-only STTD on ranking while degrading calibration.

On the controlled five-seed EdNet stream (batch size $128$, final-model evaluation, Appendix Table~\ref{tab:ednet_boundary}), the cumulative-support gap is narrow ($0.74550$ to $0.75028$), Hidden-only STTD recovers most of that small margin ($0.74895$), and reservoir replay lowers overall ranking ($0.74080$) while attaining the strongest New-early@3 value ($0.78487$). Complementary appendix tables verify that the expanded Assist2009 trajectory ranking direction persists across task-macro, interaction-micro, and learner-macro aggregations (Appendix Table~\ref{tab:round3_learner_statistics}), separate schedule, token, and cached-target replay dimensions (Appendix Tables~\ref{tab:e3_schedule_accounting}, \ref{tab:e3_token_step_curve}, and~\ref{tab:e3_cached_replay}), and characterize calibration temperature scaling and descriptive stream conditionality (Appendix Tables~\ref{tab:temperature_audit} and~\ref{tab:conditionality}).

\section{Discussion and Conclusion}
\label{sec:discussion}

Our findings establish item-identity visibility as a protocol contract that a chronological split alone does not specify. Under matched item-level capacity and training schedules, global closed-vocabulary indexing and strict Shared-OOV mapping produce near-zero aggregate AUC differences across both Assist2009 and Assist2012, and alternative fixed-capacity unavailable-item encodings remain within narrow margins. Yet the boundary audit shows that $6.92\%$ of Assist2009 test targets and $12.17\%$ of Assist2012 test targets are genuinely unseen at their task boundaries, and predictions on those unseen items remain near chance. The benchmark therefore makes its primary contribution through auditability rather than by attributing large aggregate gaps to vocabulary indexing alone: it enforces training-history-only addressability and keeps historical retention, newly visible adaptation, and unseen-item prediction cleanly separated.

Once this boundary contract is fixed, evaluating STTD alongside matched comparators and mechanism diagnostics delineates sharp empirical boundaries for hidden-state regularization in continual knowledge tracing. On the standard multi-skill expanded Assist2009 stream, per-timestep hidden-state trajectory matching outperforms sequential fine-tuning, output-logit distillation, state-increment matching, and matched historical-label supervision, and boundary hidden-state caching achieves exact numerical equivalence without online teacher passes. At the same time, three boundary results constrain any claim of universal effectiveness. First, STTD shows no confirmed boundary-visible gain on Assist2012, where standard continual-learning baselines (EWC, LwF, SI, MAS, and low-memory replay) also fail to improve meaningfully over sequential fine-tuning. Second, reducing hidden-state drift on held-out historical sequences does not guarantee lower historical prediction loss, as demonstrated directly on Assist2012. Third, masking Assist2009 test targets to one row per item attempt reverses the STTD-minus-sequential difference across all five seeds, showing that the positive Assist2009 effect depends on the row-expanded multi-skill scoring unit.

Two additional patterns point toward promising directions for continual KT beyond single-vector recurrent state matching. First, because memory-augmented and attention-based KT models do not summarize learner history in a single recurrent vector, hidden-state MSE does not transfer directly to architectures such as DKVMN or Transformers; extending continual regularization to modern backbones will likely require preserving key-value memory profiles or layer-wise attention representations alongside side information (such as item text, knowledge components, or online difficulty estimates) for unseen items. Second, in the descriptive conditionality analysis across Assist2009, Assist2012, and EdNet (Appendix Table~\ref{tab:conditionality}), probe repetition exhibits a direction-consistent negative correlation with STTD gain across all three streams, suggesting that diverse historical probe coverage is more informative than repeatedly cycling through a narrow subset of stored sequences.

\textbf{Limitations.}
Several boundaries govern the scope of these findings. First, equal probe or buffer capacity does not imply a single unified compute budget: online teacher passes, boundary cache capture, wall-clock time, and peak memory remain distinct resource axes reported side by side rather than collapsed into one cost curve. Second, the primary protocol operates under an item-only input regime; dynamic concept vocabularies, item text, and cross-learner graph channels introduce separate visibility contracts that remain outside the present scope. Third, our Assist2009 scoring-unit audit masks saved test predictions without re-splitting and retraining on deduplicated item logs, and our experiments focus on Assist2009, Assist2012, and EdNet primarily with recurrent backbones. Fully deduplicated retraining, stronger modern KT architectures, and newer large-scale educational streams are natural priorities for subsequent benchmark extensions.

\textbf{Conclusion.}
Continual knowledge tracing under expanding exercise spaces requires declaring item-identity visibility alongside temporal interaction splits. We formalize this requirement through a strict dynamic item-incremental benchmark that expands direct item addressability solely through training history and audits old, newly visible, and unseen targets at every task boundary. Matched item-level controls show that visibility policy must be stated as an explicit measurement contract even when aggregate accuracy changes little. Under this strict boundary-visible protocol, our evaluation of STTD, cached-target controls, hidden-drift diagnostics, and scoring-unit audits demonstrates both when per-timestep trajectory matching recovers historical support and why event-unit definitions and stream structure strictly bound hidden-state regularization. Together, the protocol and diagnostic controls establish an auditable baseline for future continual knowledge tracing research.

\bibliographystyle{ACM-Reference-Format}
\bibliography{references}


\begin{thebibliography}{42}


\ifx \showCODEN    \undefined \def \showCODEN     #1{\unskip}     \fi
\ifx \showISBNx    \undefined \def \showISBNx     #1{\unskip}     \fi
\ifx \showISBNxiii \undefined \def \showISBNxiii  #1{\unskip}     \fi
\ifx \showISSN     \undefined \def \showISSN      #1{\unskip}     \fi
\ifx \showLCCN     \undefined \def \showLCCN      #1{\unskip}     \fi
\ifx \shownote     \undefined \def \shownote      #1{#1}          \fi
\ifx \showarticletitle \undefined \def \showarticletitle #1{#1}   \fi
\ifx \showURL      \undefined \def \showURL       {\relax}        \fi
\providecommand\bibfield[2]{#2}
\providecommand\bibinfo[2]{#2}
\providecommand\natexlab[1]{#1}
\providecommand\showeprint[2][]{arXiv:#2}
\makeatletter
\@ifundefined{NAT@parse@date}{}{\let\NAT@parse@date@orig\NAT@parse@date}
\@ifundefined{NAT@parse@date}{}{\def\NAT@parse@date#1#2#3#4#5#6@@{\NAT@parse@date@orig#1#2#3#4#5#6@@\def\NAT@tempyear{0000}\def\NAT@tempexlab{{?}}\ifx\NAT@year\NAT@tempyear\ifx\NAT@exlab\NAT@tempexlab\def\NAT@date{[n.\,d.]}\else\edef\NAT@date{[n.\,d.]\NAT@exlab}\fi\fi}}
\makeatother

\bibitem[Abdelrahman et~al\mbox{.}(2023)]%
        {abdelrahman2023survey}
\bibfield{author}{\bibinfo{person}{Ghodai Abdelrahman}, \bibinfo{person}{Qing
  Wang}, {and} \bibinfo{person}{Bernardo~Pereira Nunes}.}
  \bibinfo{year}{2023}\natexlab{}.
\newblock \showarticletitle{Knowledge Tracing: A Survey}.
\newblock \bibinfo{journal}{\emph{Comput. Surveys}} \bibinfo{volume}{55},
  \bibinfo{number}{11} (\bibinfo{year}{2023}), \bibinfo{pages}{1--37}.
\newblock


\bibitem[Aljundi et~al\mbox{.}(2018)]%
        {aljundi2018mas}
\bibfield{author}{\bibinfo{person}{Rahaf Aljundi}, \bibinfo{person}{Francesca
  Babiloni}, \bibinfo{person}{Mohamed Elhoseiny}, \bibinfo{person}{Marcus
  Rohrbach}, {and} \bibinfo{person}{Tinne Tuytelaars}.}
  \bibinfo{year}{2018}\natexlab{}.
\newblock \showarticletitle{Memory Aware Synapses: Learning What (not) to
  Forget}. In \bibinfo{booktitle}{\emph{ECCV}}, Vol.~\bibinfo{volume}{11207}.
  \bibinfo{pages}{144--161}.
\newblock


\bibitem[Badran and Preisach(2025)]%
        {badran2024label}
\bibfield{author}{\bibinfo{person}{Yahya Badran} {and}
  \bibinfo{person}{Christine Preisach}.} \bibinfo{year}{2025}\natexlab{}.
\newblock \showarticletitle{Addressing Label Leakage in Knowledge Tracing
  Models}. In \bibinfo{booktitle}{\emph{CSEDU}}, Vol.~\bibinfo{volume}{2}.
  \bibinfo{pages}{85--95}.
\newblock


\bibitem[Brier(1950)]%
        {brier1950verification}
\bibfield{author}{\bibinfo{person}{Glenn~W. Brier}.}
  \bibinfo{year}{1950}\natexlab{}.
\newblock \showarticletitle{Verification of Forecasts Expressed in Terms of
  Probability}.
\newblock \bibinfo{journal}{\emph{Monthly Weather Review}}
  \bibinfo{volume}{78}, \bibinfo{number}{1} (\bibinfo{year}{1950}),
  \bibinfo{pages}{1--3}.
\newblock


\bibitem[Buzzega et~al\mbox{.}(2020)]%
        {buzzega2020dark}
\bibfield{author}{\bibinfo{person}{Pietro Buzzega}, \bibinfo{person}{Matteo
  Boschini}, \bibinfo{person}{Angelo Porrello}, \bibinfo{person}{Davide Abati},
  {and} \bibinfo{person}{Simone Calderara}.} \bibinfo{year}{2020}\natexlab{}.
\newblock \showarticletitle{Dark Experience for General Continual Learning: A
  Strong, Simple Baseline}. In \bibinfo{booktitle}{\emph{NeurIPS}}.
\newblock


\bibitem[Cheng et~al\mbox{.}(2024)]%
        {cheng2024dygkt}
\bibfield{author}{\bibinfo{person}{Ke Cheng}, \bibinfo{person}{Linzhi Peng},
  \bibinfo{person}{Pengyang Wang}, \bibinfo{person}{Junchen Ye},
  \bibinfo{person}{Leilei Sun}, {and} \bibinfo{person}{Bowen Du}.}
  \bibinfo{year}{2024}\natexlab{}.
\newblock \showarticletitle{{DyGKT}: Dynamic Graph Learning for Knowledge
  Tracing}. In \bibinfo{booktitle}{\emph{KDD}}. \bibinfo{pages}{409--420}.
\newblock


\bibitem[Choi et~al\mbox{.}(2020)]%
        {choi2020ednet}
\bibfield{author}{\bibinfo{person}{Youngduck Choi}, \bibinfo{person}{Youngnam
  Lee}, \bibinfo{person}{Dongmin Shin}, \bibinfo{person}{Junghyun Cho},
  \bibinfo{person}{Seoyon Park}, \bibinfo{person}{Seewoo Lee},
  \bibinfo{person}{Jineon Baek}, \bibinfo{person}{Chan Bae},
  \bibinfo{person}{Byungsoo Kim}, {and} \bibinfo{person}{Jaewe Heo}.}
  \bibinfo{year}{2020}\natexlab{}.
\newblock \showarticletitle{EdNet: A Large-Scale Hierarchical Dataset in
  Education}. In \bibinfo{booktitle}{\emph{AIED}},
  Vol.~\bibinfo{volume}{12164}. \bibinfo{pages}{69--73}.
\newblock


\bibitem[Corbett and Anderson(1994)]%
        {corbett1994knowledge}
\bibfield{author}{\bibinfo{person}{Albert~T. Corbett} {and}
  \bibinfo{person}{John~R. Anderson}.} \bibinfo{year}{1994}\natexlab{}.
\newblock \showarticletitle{Knowledge Tracing: Modeling the Acquisition of
  Procedural Knowledge}.
\newblock \bibinfo{journal}{\emph{User Modeling and User-Adapted Interaction}}
  \bibinfo{volume}{4}, \bibinfo{number}{4} (\bibinfo{year}{1994}),
  \bibinfo{pages}{253--278}.
\newblock


\bibitem[Gao et~al\mbox{.}(2025)]%
        {gao2025kt2}
\bibfield{author}{\bibinfo{person}{Xiang-Dong Gao}, \bibinfo{person}{Qiucheng
  Wu}, \bibinfo{person}{Yang Zhang}, \bibinfo{person}{Xuechen Liu},
  \bibinfo{person}{Kaizhi Qian}, \bibinfo{person}{Ying Xu}, {and}
  \bibinfo{person}{Shiyu Chang}.} \bibinfo{year}{2025}\natexlab{}.
\newblock \showarticletitle{A Hierarchical Probabilistic Framework for
  Incremental Knowledge Tracing in Classroom Settings}.
\newblock \bibinfo{journal}{\emph{arXiv}}  \bibinfo{volume}{abs/2506.09393}
  (\bibinfo{year}{2025}).
\newblock


\bibitem[Ghosh et~al\mbox{.}(2020)]%
        {ghosh2020context}
\bibfield{author}{\bibinfo{person}{Aritra Ghosh}, \bibinfo{person}{Neil~T.
  Heffernan}, {and} \bibinfo{person}{Andrew~S. Lan}.}
  \bibinfo{year}{2020}\natexlab{}.
\newblock \showarticletitle{Context-Aware Attentive Knowledge Tracing}. In
  \bibinfo{booktitle}{\emph{KDD}}. \bibinfo{pages}{2330--2339}.
\newblock


\bibitem[Guo et~al\mbox{.}(2017)]%
        {guo2017calibration}
\bibfield{author}{\bibinfo{person}{Chuan Guo}, \bibinfo{person}{Geoff Pleiss},
  \bibinfo{person}{Yu Sun}, {and} \bibinfo{person}{Kilian~Q. Weinberger}.}
  \bibinfo{year}{2017}\natexlab{}.
\newblock \showarticletitle{On Calibration of Modern Neural Networks}. In
  \bibinfo{booktitle}{\emph{ICML}}, Vol.~\bibinfo{volume}{70}.
  \bibinfo{pages}{1321--1330}.
\newblock


\bibitem[Guo et~al\mbox{.}(2024)]%
        {guo2024cold}
\bibfield{author}{\bibinfo{person}{Yuxiang Guo}, \bibinfo{person}{Shuanghong
  Shen}, \bibinfo{person}{Qi Liu}, \bibinfo{person}{Zhenya Huang},
  \bibinfo{person}{Linbo Zhu}, \bibinfo{person}{Yu Su}, {and}
  \bibinfo{person}{Enhong Chen}.} \bibinfo{year}{2024}\natexlab{}.
\newblock \showarticletitle{Mitigating Cold-Start Problems in Knowledge Tracing
  with Large Language Models: An Attribute-Aware Approach}. In
  \bibinfo{booktitle}{\emph{CIKM}}. \bibinfo{pages}{727--736}.
\newblock


\bibitem[Hinton et~al\mbox{.}(2015)]%
        {hinton2015distilling}
\bibfield{author}{\bibinfo{person}{Geoffrey~E. Hinton}, \bibinfo{person}{Oriol
  Vinyals}, {and} \bibinfo{person}{Jeffrey Dean}.}
  \bibinfo{year}{2015}\natexlab{}.
\newblock \showarticletitle{Distilling the Knowledge in a Neural Network}.
\newblock \bibinfo{journal}{\emph{CoRR}}  \bibinfo{volume}{abs/1503.02531}
  (\bibinfo{year}{2015}).
\newblock


\bibitem[Jr. et~al\mbox{.}(2009)]%
        {pavlik2009performance}
\bibfield{author}{\bibinfo{person}{Philip I.~Pavlik Jr.}, \bibinfo{person}{Hao
  Cen}, {and} \bibinfo{person}{Kenneth~R. Koedinger}.}
  \bibinfo{year}{2009}\natexlab{}.
\newblock \showarticletitle{Performance Factors Analysis: A New Alternative to
  Knowledge Tracing}. In \bibinfo{booktitle}{\emph{AIED}}.
  \bibinfo{pages}{531--538}.
\newblock


\bibitem[Jung et~al\mbox{.}(2024)]%
        {jung2024clst}
\bibfield{author}{\bibinfo{person}{Heeseok Jung}, \bibinfo{person}{Jaesang
  Yoo}, \bibinfo{person}{Yohaan Yoon}, {and} \bibinfo{person}{Yeonju Jang}.}
  \bibinfo{year}{2024}\natexlab{}.
\newblock \showarticletitle{{CLST}: Cold-Start Mitigation in Knowledge Tracing
  by Aligning a Generative Language Model as a Student Knowledge Tracer}.
\newblock \bibinfo{journal}{\emph{arXiv}}  \bibinfo{volume}{abs/2406.10296}
  (\bibinfo{year}{2024}).
\newblock


\bibitem[Kirkpatrick et~al\mbox{.}(2017)]%
        {kirkpatrick2016overcoming}
\bibfield{author}{\bibinfo{person}{James Kirkpatrick}, \bibinfo{person}{Razvan
  Pascanu}, \bibinfo{person}{Neil Rabinowitz}, \bibinfo{person}{Joel Veness},
  \bibinfo{person}{Guillaume Desjardins}, \bibinfo{person}{Andrei~A. Rusu},
  \bibinfo{person}{Kieran Milan}, \bibinfo{person}{John Quan},
  \bibinfo{person}{Tiago Ramalho}, \bibinfo{person}{Agnieszka
  Grabska-Barwinska}, \bibinfo{person}{Demis Hassabis},
  \bibinfo{person}{Claudia Clopath}, \bibinfo{person}{Dharshan Kumaran}, {and}
  \bibinfo{person}{Raia Hadsell}.} \bibinfo{year}{2017}\natexlab{}.
\newblock \showarticletitle{Overcoming catastrophic forgetting in neural
  networks}.
\newblock \bibinfo{journal}{\emph{Proceedings of the National Academy of
  Sciences}} \bibinfo{volume}{114}, \bibinfo{number}{13}
  (\bibinfo{year}{2017}), \bibinfo{pages}{3521--3526}.
\newblock


\bibitem[Lange et~al\mbox{.}(2021)]%
        {delange2021continual}
\bibfield{author}{\bibinfo{person}{Matthias~De Lange}, \bibinfo{person}{Rahaf
  Aljundi}, \bibinfo{person}{Marc Masana}, \bibinfo{person}{Sarah Parisot},
  \bibinfo{person}{Xu Jia}, \bibinfo{person}{Ales Leonardis},
  \bibinfo{person}{Gregory Slabaugh}, {and} \bibinfo{person}{Tinne
  Tuytelaars}.} \bibinfo{year}{2021}\natexlab{}.
\newblock \showarticletitle{A Continual Learning Survey: Defying Forgetting in
  Classification Tasks}.
\newblock \bibinfo{journal}{\emph{IEEE Transactions on Pattern Analysis and
  Machine Intelligence}} \bibinfo{volume}{44}, \bibinfo{number}{7}
  (\bibinfo{year}{2021}), \bibinfo{pages}{3366--3385}.
\newblock


\bibitem[Li and Hoiem(2016)]%
        {li2016learning}
\bibfield{author}{\bibinfo{person}{Zhizhong Li} {and} \bibinfo{person}{Derek
  Hoiem}.} \bibinfo{year}{2016}\natexlab{}.
\newblock \showarticletitle{Learning Without Forgetting}. In
  \bibinfo{booktitle}{\emph{ECCV}}, Vol.~\bibinfo{volume}{9908}.
  \bibinfo{pages}{614--629}.
\newblock


\bibitem[Liu et~al\mbox{.}(2022)]%
        {liu2022pykt}
\bibfield{author}{\bibinfo{person}{Zitao Liu}, \bibinfo{person}{Qiongqiong
  Liu}, \bibinfo{person}{Jiahao Chen}, \bibinfo{person}{Shuyan Huang},
  \bibinfo{person}{Jiliang Tang}, {and} \bibinfo{person}{Weiqi Luo}.}
  \bibinfo{year}{2022}\natexlab{}.
\newblock \showarticletitle{{pyKT}: A Python Library to Benchmark Deep Learning
  based Knowledge Tracing Models}. In \bibinfo{booktitle}{\emph{NeurIPS}}.
\newblock


\bibitem[Lopez-Paz and Ranzato(2017)]%
        {lopezpaz2017gradient}
\bibfield{author}{\bibinfo{person}{David Lopez-Paz} {and}
  \bibinfo{person}{Marc'Aurelio Ranzato}.} \bibinfo{year}{2017}\natexlab{}.
\newblock \showarticletitle{Gradient Episodic Memory for Continual Learning}.
  In \bibinfo{booktitle}{\emph{NeurIPS}}. \bibinfo{pages}{6467--6476}.
\newblock


\bibitem[Pandey and Karypis(2019)]%
        {pandey2019self}
\bibfield{author}{\bibinfo{person}{Shalini Pandey} {and}
  \bibinfo{person}{George Karypis}.} \bibinfo{year}{2019}\natexlab{}.
\newblock \showarticletitle{A Self-Attentive Model for Knowledge Tracing}. In
  \bibinfo{booktitle}{\emph{EDM}}. \bibinfo{pages}{384--389}.
\newblock


\bibitem[Pandey and Srivastava(2020)]%
        {pandey2020rkt}
\bibfield{author}{\bibinfo{person}{Shalini Pandey} {and}
  \bibinfo{person}{Jaideep Srivastava}.} \bibinfo{year}{2020}\natexlab{}.
\newblock \showarticletitle{{RKT}: Relation-Aware Self-Attention for Knowledge
  Tracing}. In \bibinfo{booktitle}{\emph{CIKM}}. \bibinfo{pages}{1205--1214}.
\newblock


\bibitem[Pardos and Heffernan(2010)]%
        {pardos2010modeling}
\bibfield{author}{\bibinfo{person}{Zachary~A. Pardos} {and}
  \bibinfo{person}{Neil~T. Heffernan}.} \bibinfo{year}{2010}\natexlab{}.
\newblock \showarticletitle{ACM UMAP}. In \bibinfo{booktitle}{\emph{User
  Modeling, Adaptation, and Personalization}}. \bibinfo{pages}{255--266}.
\newblock


\bibitem[Parisi et~al\mbox{.}(2019)]%
        {parisi2019continual}
\bibfield{author}{\bibinfo{person}{German~I. Parisi}, \bibinfo{person}{Ronald
  Kemker}, \bibinfo{person}{Jose~L. Part}, \bibinfo{person}{Christopher Kanan},
  {and} \bibinfo{person}{Stefan Wermter}.} \bibinfo{year}{2019}\natexlab{}.
\newblock \showarticletitle{Continual Lifelong Learning with Neural Networks: A
  Review}.
\newblock \bibinfo{journal}{\emph{Neural Networks}}  \bibinfo{volume}{113}
  (\bibinfo{year}{2019}), \bibinfo{pages}{54--71}.
\newblock


\bibitem[Piech et~al\mbox{.}(2015)]%
        {piech2015deep}
\bibfield{author}{\bibinfo{person}{Chris Piech}, \bibinfo{person}{Jonathan
  Bassen}, \bibinfo{person}{Jonathan Huang}, \bibinfo{person}{Surya Ganguli},
  \bibinfo{person}{Mehran Sahami}, \bibinfo{person}{Leonidas~J. Guibas}, {and}
  \bibinfo{person}{Jascha Sohl-Dickstein}.} \bibinfo{year}{2015}\natexlab{}.
\newblock \showarticletitle{Deep Knowledge Tracing}. In
  \bibinfo{booktitle}{\emph{NeurIPS}}. \bibinfo{pages}{505--513}.
\newblock


\bibitem[Rebuffi et~al\mbox{.}(2017)]%
        {rebuffi2017icarl}
\bibfield{author}{\bibinfo{person}{Sylvestre-Alvise Rebuffi},
  \bibinfo{person}{Alexander Kolesnikov}, \bibinfo{person}{Georg Sperl}, {and}
  \bibinfo{person}{Christoph~H. Lampert}.} \bibinfo{year}{2017}\natexlab{}.
\newblock \showarticletitle{iCaRL: Incremental Classifier and Representation
  Learning}. In \bibinfo{booktitle}{\emph{CVPR}}. \bibinfo{pages}{5533--5542}.
\newblock


\bibitem[Rolnick et~al\mbox{.}(2019)]%
        {rolnick2019experience}
\bibfield{author}{\bibinfo{person}{David Rolnick}, \bibinfo{person}{Arun
  Ahuja}, \bibinfo{person}{Jonathan Schwarz}, \bibinfo{person}{Timothy
  Lillicrap}, {and} \bibinfo{person}{Greg Wayne}.}
  \bibinfo{year}{2019}\natexlab{}.
\newblock \showarticletitle{Experience Replay for Continual Learning}.
\newblock \bibinfo{journal}{\emph{arXiv}}  \bibinfo{volume}{abs/1811.11682}
  (\bibinfo{year}{2019}).
\newblock


\bibitem[Romero et~al\mbox{.}(2015)]%
        {romero2015fitnets}
\bibfield{author}{\bibinfo{person}{Adriana Romero}, \bibinfo{person}{Nicolas
  Ballas}, \bibinfo{person}{Samira~Ebrahimi Kahou}, \bibinfo{person}{Antoine
  Chassang}, \bibinfo{person}{Carlo Gatta}, {and} \bibinfo{person}{Yoshua
  Bengio}.} \bibinfo{year}{2015}\natexlab{}.
\newblock \showarticletitle{{FitNets}: Hints for Thin Deep Nets}. In
  \bibinfo{booktitle}{\emph{ICLR}}.
\newblock


\bibitem[Rusu et~al\mbox{.}(2016)]%
        {rusu2016progressive}
\bibfield{author}{\bibinfo{person}{Andrei~A. Rusu}, \bibinfo{person}{Neil~C.
  Rabinowitz}, \bibinfo{person}{Guillaume Desjardins}, \bibinfo{person}{Hubert
  Soyer}, \bibinfo{person}{James Kirkpatrick}, \bibinfo{person}{Koray
  Kavukcuoglu}, \bibinfo{person}{Razvan Pascanu}, {and} \bibinfo{person}{Raia
  Hadsell}.} \bibinfo{year}{2016}\natexlab{}.
\newblock \showarticletitle{Progressive Neural Networks}.
\newblock \bibinfo{journal}{\emph{arXiv}}  \bibinfo{volume}{abs/1606.04671}
  (\bibinfo{year}{2016}).
\newblock


\bibitem[Saric-Grgic et~al\mbox{.}(2024)]%
        {saric2024twentyfive}
\bibfield{author}{\bibinfo{person}{I. Saric-Grgic}, \bibinfo{person}{A.
  Grubisic}, {and} \bibinfo{person}{A. Gaspar}.}
  \bibinfo{year}{2024}\natexlab{}.
\newblock \showarticletitle{Twenty-five years of Bayesian knowledge tracing: a
  systematic review}.
\newblock \bibinfo{journal}{\emph{User Modeling and User-Adapted Interaction}}
  \bibinfo{volume}{34} (\bibinfo{year}{2024}), \bibinfo{pages}{1127--1173}.
\newblock


\bibitem[Shen et~al\mbox{.}(2024)]%
        {shen2024survey}
\bibfield{author}{\bibinfo{person}{Shuanghong Shen}, \bibinfo{person}{Qi Liu},
  \bibinfo{person}{Zhenya Huang}, \bibinfo{person}{Yonghe Zheng},
  \bibinfo{person}{Minghao Yin}, \bibinfo{person}{Minjuan Wang}, {and}
  \bibinfo{person}{Enhong Chen}.} \bibinfo{year}{2024}\natexlab{}.
\newblock \showarticletitle{A Survey of Knowledge Tracing: Models, Variants,
  and Applications}.
\newblock \bibinfo{journal}{\emph{IEEE Transactions on Learning Technologies}}
  \bibinfo{volume}{17} (\bibinfo{year}{2024}), \bibinfo{pages}{1898--1919}.
\newblock


\bibitem[Shin et~al\mbox{.}(2020)]%
        {shin2020saint}
\bibfield{author}{\bibinfo{person}{Dongmin Shin}, \bibinfo{person}{Yugeun
  Shim}, \bibinfo{person}{Hangyeol Yu}, \bibinfo{person}{Seewoo Lee},
  \bibinfo{person}{Byungsoo Kim}, {and} \bibinfo{person}{Youngduck Choi}.}
  \bibinfo{year}{2020}\natexlab{}.
\newblock \showarticletitle{Towards an Appropriate Query, Key, and Value
  Computation for Knowledge Tracing}.
\newblock \bibinfo{journal}{\emph{arXiv}}  \bibinfo{volume}{abs/2002.07033}
  (\bibinfo{year}{2020}).
\newblock


\bibitem[Shin et~al\mbox{.}(2017)]%
        {shin2017generative}
\bibfield{author}{\bibinfo{person}{Hanul Shin}, \bibinfo{person}{Jung~Kwon
  Lee}, \bibinfo{person}{Jaehong Kim}, {and} \bibinfo{person}{Jiwon Kim}.}
  \bibinfo{year}{2017}\natexlab{}.
\newblock \showarticletitle{Continual Learning with Deep Generative Replay}. In
  \bibinfo{booktitle}{\emph{NeurIPS}}. \bibinfo{pages}{2990--2999}.
\newblock


\bibitem[van~de Ven and Tolias(2019)]%
        {vandeven2019three}
\bibfield{author}{\bibinfo{person}{Gido~M. van~de Ven} {and}
  \bibinfo{person}{Andreas~S. Tolias}.} \bibinfo{year}{2019}\natexlab{}.
\newblock \showarticletitle{Three Scenarios for Continual Learning}.
\newblock \bibinfo{journal}{\emph{arXiv}}  \bibinfo{volume}{abs/1904.07734}
  (\bibinfo{year}{2019}).
\newblock


\bibitem[Wang et~al\mbox{.}(2024)]%
        {wang2023comprehensive}
\bibfield{author}{\bibinfo{person}{Liyuan Wang}, \bibinfo{person}{Xingxing
  Zhang}, \bibinfo{person}{Hang Su}, {and} \bibinfo{person}{Jun Zhu}.}
  \bibinfo{year}{2024}\natexlab{}.
\newblock \showarticletitle{A Comprehensive Survey of Continual Learning:
  Theory, Method and Application}.
\newblock \bibinfo{journal}{\emph{IEEE Transactions on Pattern Analysis and
  Machine Intelligence}} \bibinfo{volume}{46}, \bibinfo{number}{8}
  (\bibinfo{year}{2024}), \bibinfo{pages}{5362--5383}.
\newblock


\bibitem[Wong and Ramasamy(2024)]%
        {wong2024architectural}
\bibfield{author}{\bibinfo{person}{Cheryl Sze~Yin Wong} {and}
  \bibinfo{person}{Savitha Ramasamy}.} \bibinfo{year}{2024}\natexlab{}.
\newblock \showarticletitle{Architectural Adaptation and Regularization of
  Attention Networks for Incremental Knowledge Tracing}. In
  \bibinfo{booktitle}{\emph{LAK}}. \bibinfo{pages}{757--762}.
\newblock


\bibitem[Wong et~al\mbox{.}(2022)]%
        {wong2022incremental}
\bibfield{author}{\bibinfo{person}{Cheryl Sze~Yin Wong}, \bibinfo{person}{Yang
  Yang}, \bibinfo{person}{Nancy~F. Chen}, {and} \bibinfo{person}{Savitha
  Ramasamy}.} \bibinfo{year}{2022}\natexlab{}.
\newblock \showarticletitle{Incremental Context Aware Attentive Knowledge
  Tracing}. In \bibinfo{booktitle}{\emph{ICASSP}}. \bibinfo{publisher}{IEEE},
  \bibinfo{pages}{3993--3997}.
\newblock


\bibitem[Yeung(2019)]%
        {yeung2019deep}
\bibfield{author}{\bibinfo{person}{Chun-Kit Yeung}.}
  \bibinfo{year}{2019}\natexlab{}.
\newblock \showarticletitle{Deep-IRT: Make Deep Learning Based Knowledge
  Tracing Explainable Using Item Response Theory}. In
  \bibinfo{booktitle}{\emph{EDM}}.
\newblock


\bibitem[Yeung and Yeung(2018)]%
        {yeung2018addressing}
\bibfield{author}{\bibinfo{person}{Chun-Kit Yeung} {and}
  \bibinfo{person}{Dit-Yan Yeung}.} \bibinfo{year}{2018}\natexlab{}.
\newblock \showarticletitle{Addressing Two Problems in Deep Knowledge Tracing
  via Prediction-Consistent Regularization}. In
  \bibinfo{booktitle}{\emph{L@S}}. \bibinfo{publisher}{ACM},
  \bibinfo{pages}{5:1--5:10}.
\newblock


\bibitem[Yin et~al\mbox{.}(2023)]%
        {yin2023tracing}
\bibfield{author}{\bibinfo{person}{Yu Yin}, \bibinfo{person}{Le Dai},
  \bibinfo{person}{Zhenya Huang}, \bibinfo{person}{Shuanghong Shen},
  \bibinfo{person}{Fei Wang}, \bibinfo{person}{Qi Liu}, \bibinfo{person}{Enhong
  Chen}, {and} \bibinfo{person}{Xin Li}.} \bibinfo{year}{2023}\natexlab{}.
\newblock \showarticletitle{Tracing Knowledge Instead of Patterns: Stable
  Knowledge Tracing with Diagnostic Transformer}. In
  \bibinfo{booktitle}{\emph{WWW}}. \bibinfo{pages}{855--864}.
\newblock


\bibitem[Zenke et~al\mbox{.}(2017)]%
        {zenke2017synaptic}
\bibfield{author}{\bibinfo{person}{Friedemann Zenke}, \bibinfo{person}{Ben
  Poole}, {and} \bibinfo{person}{Surya Ganguli}.}
  \bibinfo{year}{2017}\natexlab{}.
\newblock \showarticletitle{Continual Learning Through Synaptic Intelligence}.
  In \bibinfo{booktitle}{\emph{ICML}}, Vol.~\bibinfo{volume}{70}.
  \bibinfo{pages}{3987--3995}.
\newblock


\bibitem[Zhang et~al\mbox{.}(2017)]%
        {zhang2017dynamic}
\bibfield{author}{\bibinfo{person}{Jiani Zhang}, \bibinfo{person}{Xingjian
  Shi}, \bibinfo{person}{Irwin King}, {and} \bibinfo{person}{Dit-Yan Yeung}.}
  \bibinfo{year}{2017}\natexlab{}.
\newblock \showarticletitle{Dynamic Key-Value Memory Networks for Knowledge
  Tracing}. In \bibinfo{booktitle}{\emph{WWW}}. \bibinfo{pages}{765--774}.
\newblock


\end{thebibliography}

\newpage
\appendix
\section{Appendix}
\label{sec:appendix}

This appendix provides the protocol lifecycle, automated causality and visibility audits, full configuration tables, and complementary cross-stream, backbone, replay, and calibration studies supporting the main text. Each table explicitly specifies its evaluation clock (boundary-visible versus final-model task-macro evaluation) and training family so that distinct experimental regimes remain cleanly separated.

\begin{table*}[t]
\centering
\small
\caption{Exploratory backbone boundary under the strict dynamic item-incremental protocol. Values are final-model task-macro AUC with $t$-based 95\% confidence intervals over seeds 42--44. Direction uses the point-estimate difference and is not a significance claim. Bold marks the better final-model macro AUC per backbone-dataset pair.}
\label{tab:backbone_boundary}
\begin{tabular}{lllcc}
\toprule
\rowcolor{tblhead}
\textbf{Backbone} & \textbf{Dataset} & \textbf{Sequential AUC [95\% CI]} & \textbf{Cumulative AUC [95\% CI]} & \textbf{Direction} \\
\midrule
\multirow{3}{*}{DeepIRT} & Assist2009 & 0.68098 [0.67026, 0.69170] & \textbf{0.70551 [0.70028, 0.71073]} & Cum $>$ Seq \\
 & \cellcolor{tblstripe}Assist2012 & \cellcolor{tblstripe}0.66889 [0.65577, 0.68202] & \cellcolor{tblstripe}\textbf{0.68093 [0.66930, 0.69256]} & \cellcolor{tblstripe}Cum $>$ Seq \\
 & EdNet & \textbf{0.72958 [0.72655, 0.73261]} & 0.72608 [0.72530, 0.72687] & Seq $>$ Cum \\
\midrule
\multirow{3}{*}{DKVMN} & Assist2009 & 0.69095 [0.68890, 0.69299] & \textbf{0.72504 [0.71379, 0.73629]} & Cum $>$ Seq \\
 & \cellcolor{tblstripe}Assist2012 & \cellcolor{tblstripe}0.67347 [0.65661, 0.69033] & \cellcolor{tblstripe}\textbf{0.68322 [0.66855, 0.69788]} & \cellcolor{tblstripe}Cum $>$ Seq \\
 & EdNet & 0.74092 [0.73733, 0.74450] & \textbf{0.74426 [0.74270, 0.74582]} & Cum $>$ Seq \\
\midrule
\multirow{3}{*}{DTransformer} & Assist2009 & \textbf{0.68063 [0.67721, 0.68406]} & 0.67593 [0.66919, 0.68267] & Seq $>$ Cum \\
 & \cellcolor{tblstripe}Assist2012 & \cellcolor{tblstripe}0.69372 [0.68704, 0.70040] & \cellcolor{tblstripe}\textbf{0.69498 [0.69122, 0.69873]} & \cellcolor{tblstripe}Tie/mixed \\
 & EdNet & 0.74907 [0.74687, 0.75126] & \textbf{0.75195 [0.75083, 0.75307]} & Cum $>$ Seq \\
\bottomrule
\end{tabular}
\end{table*}

\subsection{Additional Backbone Results}

Table~\ref{tab:backbone_boundary} reports a three-seed exploratory comparison of sequential fine-tuning and cumulative retraining on DeepIRT~\citep{yeung2019deep}, DKVMN~\citep{zhang2017dynamic}, and DTransformer~\citep{yin2023tracing} under final-model task-macro evaluation. The table examines only the sequential-versus-cumulative direction under the strict dynamic item mapping and does not evaluate STTD. That direction varies across both architectures and streams: DeepIRT exhibits a positive cumulative gap on Assist2009 and Assist2012 but reverses on EdNet; DKVMN retains a cumulative advantage across all three streams; DTransformer reverses on Assist2009, ties closely on Assist2012, and recovers a modest cumulative margin on EdNet. The cumulative-support gap is therefore backbone- and stream-dependent under the strict item-only protocol.

\subsection{Protocol Lifecycle and Audits}

\begin{algorithm}
\caption{Strict dynamic item-incremental lifecycle}
\label{alg:dynamic_protocol}
\small
\begin{algorithmic}[1]
\STATE Partition the interaction stream into five equal-time tasks.
\FOR{task $t=1,\dots,5$}
    \STATE Split task $t$ into train, validation, and test tail slices with ratios 80/10/10.
    \STATE Build the visible item vocabulary $\mathcal{V}_t$ from training history through task $t$.
    \STATE Expose direct item identities only for items in $\mathcal{V}_t$; map items outside $\mathcal{V}_t$ to shared OOV index $0$ for both inputs and targets.
    \STATE Train the selected strategy on task $t$, revisiting prior training data only when explicitly permitted.
    \STATE Retain the boundary last-epoch checkpoint $\theta_t$ without expanding $\mathcal{V}_t$.
    \STATE Evaluate $\theta_t$ on $\mathcal{D}^{\mathrm{te}}_t$ and audit old, newly visible, and unseen target slices.
\ENDFOR
\end{algorithmic}
\end{algorithm}

Algorithm~\ref{alg:dynamic_protocol} summarizes the task-wise benchmark lifecycle. Equal-time partitioning divides the global timestamp range into five chronological blocks, and each block is partitioned into 80/10/10 train, validation, and test tail slices before sequence construction. Only training history expands $\mathcal{V}_t$. Automated audits verify four invariants: dynamic remapping under $\phi_t$, past-only addressability of item-specific rows, training-history-only construction of $\mathcal{V}_t$, and zero future-item placeholders.

\begin{table}[t]
\centering
\scriptsize
\caption{Automated sequence-causality audit. Sequences are constructed independently after the task and split partitions are fixed. Evaluation uses only earlier responses in the same test chunk.}
\label{tab:round3_sequence_causality}
\resizebox{\columnwidth}{!}{%
\begin{tabular}{lrrrr}
\toprule
\rowcolor{tblhead}
\textbf{Dataset} & \textbf{Test chunks} & \textbf{Scored targets} & \textbf{Cross-split duplicates} & \textbf{Order violations} \\
\midrule
Assist2009 & 1,303 & 44,620 & 0 & 0 \\
\rowcolor{tblstripe}
Assist2012 & 16,808 & 249,035 & 0 & 0 \\
\bottomrule
\end{tabular}%
}
\end{table}

Table~\ref{tab:round3_sequence_causality} summarizes the automated sequence-causality audit. Because task and split boundaries are fixed before grouping by learner and chunking to length $200$, no sequence crosses a split or task boundary, and test predictions condition only on earlier responses within the same test chunk. Both Assist2009 and Assist2012 exhibit zero cross-split raw-record overlap and zero within-learner temporal-order violations.

For Assist2009, the five equal-time blocks contain $49{,}237$, $52{,}604$, $72{,}078$, $149{,}928$, and $135{,}361$ interaction rows, while the visible vocabulary grows from $7{,}666$ to $17{,}323$ items. For Assist2012, the five blocks contain $770{,}562$, $640{,}303$, $558{,}043$, $420{,}066$, and $269{,}429$ rows, with the visible vocabulary expanding from $29{,}821$ to $50{,}996$ items. Table~\ref{tab:task_unseen_counts} reports the exact unseen test-target counts at each task boundary alongside the final-vocabulary totals, showing how evaluating retroactively with the final vocabulary hides a large fraction of targets that were unavailable at earlier boundaries.

\begin{table*}[t]
\centering
\small
\caption{Unseen test-target counts under the strict dynamic item vocabulary at each task boundary, alongside the boundary-clock and final-vocabulary totals (over 44,620 scored targets on Assist2009 and 249,035 on Assist2012). Evaluating with the final vocabulary retroactively exposes items that were unavailable at earlier boundaries.}
\label{tab:task_unseen_counts}
\resizebox{\textwidth}{!}{%
\begin{tabular}{lrrrrrcc}
\toprule
\rowcolor{tblhead}
\textbf{Dataset} & \textbf{Task 1} & \textbf{Task 2} & \textbf{Task 3} & \textbf{Task 4} & \textbf{Task 5} & \textbf{Boundary unseen total} & \textbf{Final-vocab unseen total} \\
\midrule
\textbf{Assist2009} & 2,202 & 287 & 511 & 24 & 62 & \textbf{3,086 (6.92\%)} & 225 (0.50\%) \\
\rowcolor{tblstripe}
\textbf{Assist2012} & 11,881 & 4,248 & 10,641 & 2,822 & 726 & \textbf{30,318 (12.17\%)} & 10,385 (4.17\%) \\
\bottomrule
\end{tabular}%
}
\end{table*}

\begin{table*}[t]
\centering
\small
\caption{Fixed-capacity identity controls for sequential fine-tuning (final-model evaluation; Assist2009 uses batch size 128 and Assist2012 uses batch size 8). All rows within a dataset use the same temporal split, optimization, model capacity, and reserved code layout. Hash and unique-code rows are diagnostics that use unavailable raw identity and are not strict no-future-identity protocols. Paired differences are relative to Shared OOV. Bold identifies the Shared-OOV reference values rather than a performance ranking.}
\label{tab:round3_identity_capacity}
\begin{tabular}{llccc}
\toprule
\rowcolor{tblhead}
\textbf{Dataset} & \textbf{Unavailable-item representation} & \textbf{Overall AUC} & \textbf{Final-model macro AUC} & \textbf{$\Delta$Overall vs. Shared} \\
\midrule
\multirow{7}{*}{Assist2009} & Shared OOV & \textbf{0.73377 $\pm$ 0.00366} & \textbf{0.70284 $\pm$ 0.00306} & \textbf{+0.00000 $\pm$ 0.00000} \\
 & \cellcolor{tblstripe}8 hash buckets & \cellcolor{tblstripe}0.73351 $\pm$ 0.00394 & \cellcolor{tblstripe}0.70249 $\pm$ 0.00347 & \cellcolor{tblstripe}-0.00026 $\pm$ 0.00037 \\
 & 64 hash buckets & 0.73367 $\pm$ 0.00368 & 0.70278 $\pm$ 0.00305 & -0.00009 $\pm$ 0.00008 \\
 & \cellcolor{tblstripe}256 hash buckets & \cellcolor{tblstripe}0.73351 $\pm$ 0.00363 & \cellcolor{tblstripe}0.70251 $\pm$ 0.00299 & \cellcolor{tblstripe}-0.00026 $\pm$ 0.00043 \\
 & Unique frozen codes & 0.73281 $\pm$ 0.00425 & 0.70238 $\pm$ 0.00393 & -0.00095 $\pm$ 0.00236 \\
 & \cellcolor{tblstripe}Visibility-time initialization & \cellcolor{tblstripe}0.73142 $\pm$ 0.00190 & \cellcolor{tblstripe}0.70106 $\pm$ 0.00227 & \cellcolor{tblstripe}-0.00234 $\pm$ 0.00304 \\
 & Global frozen rows & 0.73359 $\pm$ 0.00367 & 0.70260 $\pm$ 0.00316 & -0.00017 $\pm$ 0.00030 \\
\midrule
\multirow{4}{*}{Assist2012} & Shared OOV & \textbf{0.65729 $\pm$ 0.00311} & \textbf{0.65755 $\pm$ 0.00325} & \textbf{+0.00000 $\pm$ 0.00000} \\
 & \cellcolor{tblstripe}Unique frozen codes & \cellcolor{tblstripe}0.65804 $\pm$ 0.00118 & \cellcolor{tblstripe}0.65852 $\pm$ 0.00114 & \cellcolor{tblstripe}+0.00076 $\pm$ 0.00393 \\
 & Visibility-time initialization & 0.65722 $\pm$ 0.00164 & 0.65781 $\pm$ 0.00184 & -0.00006 $\pm$ 0.00330 \\
 & \cellcolor{tblstripe}Global frozen rows & \cellcolor{tblstripe}0.65760 $\pm$ 0.00198 & \cellcolor{tblstripe}0.65783 $\pm$ 0.00210 & \cellcolor{tblstripe}+0.00032 $\pm$ 0.00152 \\
\bottomrule
\end{tabular}
\end{table*}

Table~\ref{tab:round3_identity_capacity} provides the complete numeric counterpart to Figure~\ref{fig:round3_identity_capacity}. Holding model capacity, temporal splits, optimization, and seeds fixed, varying the representation of unavailable items across Shared OOV, deterministic hash buckets, unique frozen codes, visibility-time initialization, and globally addressable frozen rows changes overall AUC by less than $0.0024$ on Assist2009 and less than $0.0008$ on Assist2012. These controls align with the matched boundary-visible policy bridge in Table~\ref{tab:policy_bridge}.

\subsection{Evaluation Slice Definitions}

At task boundary $t$, with cumulative training vocabulary $\mathcal{V}_t$ and shared OOV index $0$, a test target $q$ is labeled \emph{old} if $q\in\mathcal{V}_{t-1}$, \emph{new} if $q\in\mathcal{V}_t\setminus\mathcal{V}_{t-1}$, and \emph{unseen} if $q\notin\mathcal{V}_t$. Visible-target evaluation aggregates all targets in $\mathcal{V}_t$ (old union new) separately at each boundary $t$ and averages across tasks with equal weight. In auxiliary panel analyses, newly visible targets are further split chronologically per item into New-early@$k$ (first $k=3$ test interactions) and New-warm@$k$ (remaining test interactions; empty if an item has fewer than $k$ test interactions).

\subsection{Configuration and STTD Implementation}

\begin{table*}[t]
\centering
\small
\caption{Detailed configuration for the recurrent experiments. Distinct training families are declared explicitly and never pooled.}
\label{tab:configuration}
\begin{tabular}{p{0.22\textwidth}p{0.72\textwidth}}
\toprule
\rowcolor{tblhead}
\textbf{Component} & \textbf{Configuration} \\
\midrule
\textbf{DKT backbone} & Interaction embedding dimension 200; one-layer LSTM with hidden dimension 200; dropout 0.1; item-logit output layer. \\
\rowcolor{tblstripe}
\textbf{Recurrent scope} & DKT+ uses the same 200-dimensional recurrent state with prediction-consistency regularizers. qDKT uses a 300-dimensional hidden state and dropout 0.2 as an implementation and capacity check. Both scope studies use three seeds under final-model evaluation. \\
\textbf{Optimization} & Adam, learning rate $3\times10^{-4}$, gradient clipping 1.0, five epochs per task, maximum sequence length 200. Boundary last-epoch checkpoints are evaluated and inherited across tasks. Automatic mixed precision is disabled. \\
\rowcolor{tblstripe}
\textbf{Training families} & Primary boundary-visible Assist2009 and Assist2012 runs use batch size 64. Assist2012 continual-learning baselines use batch size 16. Assist2009 policy-bridge, fixed-capacity identity, objective-family, and sensitivity runs use batch size 128. Assist2012 policy-bridge, fixed-capacity identity, and low-memory replay runs use batch size 8. Controlled EdNet uses batch size 128. \\
\textbf{Hardware} & Single NVIDIA GeForce RTX 4070 Ti SUPER GPU (16\,GB memory). \\
\rowcolor{tblstripe}
\textbf{Strict mapping} & Training-history dynamic item vocabulary $\mathcal{V}_t$; shared OOV index 0 applied to both input interaction items and output target rows; zero future-item placeholders. Concept sequences are not consumed by the primary item-only DKT path. \\
\textbf{Parameter layout} & Preallocated fixed-capacity item tables keep parameter counts constant between strict and global arms; rows outside $\mathcal{V}_t$ cannot be addressed and receive zero identity-specific gradient prior to exposure. \\
\rowcolor{tblstripe}
\textbf{STTD teacher} & Deep copy of the previous-task boundary model in evaluation mode with frozen parameters and no-gradient forward pass (or mathematically equivalent boundary-cached hidden targets). Probes are remapped under $\phi_t$ prior to evaluation. \\
\textbf{Probe sampling} & Deterministic sampling without replacement from prior training sequences through task $t-1$, capped at 500 sequences in the primary setting; one cyclic probe batch (size 64) per current optimizer batch. \\
\rowcolor{tblstripe}
\textbf{STTD objective} & Primary hidden-only setting fixes $\lambda_{\mathrm{traj}}=0.5$ and $\lambda_{\mathrm{logit}}=0$ in advance; masked squared error averaged globally over all valid non-padding timesteps and hidden coordinates in the probe batch (Equation~\eqref{eq:hidden_loss}). No supervised historical-label loss. When $\lambda_{\mathrm{logit}}>0$, probabilities are temperature-scaled ($T=2$) under BCE weighted by $T^2$. \\
\textbf{Replay unit} & Reservoir sampling stores complete historical sequences rather than isolated interactions and persists across tasks. \\
\rowcolor{tblstripe}
\textbf{Calibration} & Expected calibration error (ECE) uses 15 equal-width probability bins on $[0,1]$. Validation temperature scaling fits a scalar temperature on current-task validation targets at each boundary. \\
\bottomrule
\end{tabular}
\end{table*}

Table~\ref{tab:configuration} documents the recurrent architecture, optimization rules, training families, and STTD implementation. Declaring each training family explicitly prevents pooling results across incompatible batch sizes or evaluation clocks.

\subsection{Historical-Access Fork Control}

\begin{table*}[t]
\centering
\small
\caption{Single-task fork diagnostics on Assist2009 starting from identical sequential fine-tuning anchors with fresh Adam state, averaged across task boundaries 2 and 4 over five paired seeds (95\% $t$-intervals). Adding current-task optimizer steps alone degrades Visible AUC and NLL, whereas revisiting permitted historical data improves both metrics under the specified sampler.}
\label{tab:history_fork_control}
\begin{tabular}{lcc}
\toprule
\rowcolor{tblhead}
\textbf{Fork contrast} & \textbf{Paired $\Delta$Visible AUC [95\% CI]} & \textbf{Paired $\Delta$Visible NLL [95\% CI]} \\
\midrule
Short-budget historical access (C $-$ A) & +0.01711 [+0.01502, +0.01919] & -0.01757 [-0.01941, -0.01572] \\
\rowcolor{tblstripe}
Long-budget historical access (F $-$ B) & +0.05496 [+0.05194, +0.05797] & -0.07481 [-0.07852, -0.07109] \\
\rowcolor{tblwarn}
Extra current-task optimizer steps only (B $-$ A) & -0.01230 [-0.01588, -0.00873] & +0.03207 [+0.02897, +0.03517] \\
\rowcolor{tblstripe}
Single-task STTD from sequential anchor (T $-$ A) & -0.00067 [-0.00197, +0.00062] & +0.00073 [-0.00045, +0.00192] \\
\bottomrule
\end{tabular}
\end{table*}

Table~\ref{tab:history_fork_control} details the Assist2009 single-task fork diagnostics summarized in Section~\ref{sec:sttd_results}. Starting from identical sequential fine-tuning anchors at boundaries $2$ and $4$ with fresh Adam state, adding extra current-task optimizer steps alone reduces Visible AUC ($-0.01230$) and worsens Visible NLL ($+0.03207$). Revisiting permitted historical sequences improves both metrics under short ($+0.01711$ AUC, $-0.01757$ NLL) and longer ($+0.05496$ AUC, $-0.07481$ NLL) update budgets. Applying STTD for a single isolated task from the sequential anchor yields a near-zero immediate shift ($-0.00067$), indicating that the cumulative Assist2009 trajectory effect builds across sequential task transitions rather than from a single isolated update step.

\subsection{EdNet Boundary and Storage Sensitivity}

\begin{table*}[t]
\centering
\small
\caption{Controlled five-seed EdNet comparison (final-model evaluation). All methods use the same data split and training configuration, batch size 128, and five epochs. AUC entries report mean with 95\% confidence intervals. Bold marks the best value per metric.}
\label{tab:ednet_boundary}
\resizebox{\textwidth}{!}{%
\begin{tabular}{lccccc}
\toprule
\rowcolor{tblhead}
\textbf{Method} & \textbf{Overall AUC} & \textbf{Final-model macro AUC} & \textbf{Old} & \textbf{New-early@3} & \textbf{NLL} \\
\midrule
Only current & 0.74011 [0.73937, 0.74085] & 0.74081 [0.74006, 0.74156] & 0.73650 & 0.77427 & 0.56052 \\
\rowcolor{tblstripe}
Sequential FT & 0.74463 [0.74404, 0.74523] & 0.74550 [0.74490, 0.74610] & 0.74081 & 0.77838 & 0.56138 \\
Cumulative & \textbf{0.74930 [0.74883, 0.74976]} & \textbf{0.75028 [0.74982, 0.75075]} & 0.74534 & 0.78374 & \textbf{0.55427} \\
\rowcolor{tblhi}
Hidden-only STTD & 0.74810 [0.74777, 0.74843] & 0.74895 [0.74861, 0.74930] & 0.74429 & 0.78292 & 0.55490 \\
Reservoir replay (64/batch) & 0.74139 [0.74073, 0.74205] & 0.74080 [0.74011, 0.74148] & 0.74109 & 0.78487 & 0.57448 \\
\bottomrule
\end{tabular}%
}
\end{table*}

Table~\ref{tab:ednet_boundary} reports the controlled five-seed EdNet comparison under batch size $128$ and final-model evaluation. Only-current training remains below sequential fine-tuning ($0.74081$ vs.\ $0.74550$), while cumulative retraining achieves $0.75028$. Hidden-only STTD recovers most of this narrow gap ($0.74895$) and lowers NLL ($0.56138$ to $0.55490$). Reservoir replay ($500$-sequence buffer, $64$ replay sequences per batch) lowers final-model macro AUC ($0.74080$) while attaining the strongest New-early@3 score ($0.78487$), highlighting the trade-off between aggregate ranking and early new-item adaptation.

\begin{table*}[t]
\centering
\small
\caption{Storage and objective accounting for the controlled EdNet comparison.}
\label{tab:fairness_accounting}
\begin{tabular}{lcccc}
\toprule
\rowcolor{tblhead}
\textbf{Method} & \textbf{Stored histories} & \textbf{Old supervised loss} & \textbf{Extra forwards} & \textbf{Batch policy} \\
\midrule
Sequential FT & 0 & no & none & 128 current \\
\rowcolor{tblhi}
Hidden-only STTD & 500 & no & student + teacher & 128 current + probe 64 \\
Reservoir replay & 500 & yes & none & 128 current + 64 replay \\
\rowcolor{tblstripe}
Cumulative & all history & yes & none & 128 cumulative \\
\bottomrule
\end{tabular}
\end{table*}

\begin{table*}[t]
\centering
\small
\caption{Measured online STTD resource summary for the controlled EdNet comparison. Totals aggregate five seeds and the four post-initial-task updates; peak memory is the maximum across these runs.}
\label{tab:sttd_telemetry}
\begin{tabular}{cccc}
\toprule
\rowcolor{tblhead}
\textbf{Processed probe sequences} & \textbf{Valid probe tokens} & \textbf{Student/teacher forwards} & \textbf{Peak allocated/reserved} \\
\midrule
9,162,620 & 820,852,330 & 146,600 / 146,600 & 3.85 / 5.03 GiB \\
\bottomrule
\end{tabular}
\end{table*}

\begin{table*}[t]
\centering
\scriptsize
\caption{Five-seed controlled EdNet replay sensitivity to configured reservoir capacity. Both arms use batch size 128, 64 replay sequences per batch, and five epochs. Bold marks the better value per metric.}
\label{tab:ednet_storage_sensitivity}
\resizebox{2\columnwidth}{!}{%
\begin{tabular}{lcccccc}
\toprule
\rowcolor{tblhead}
\textbf{Capacity} & \textbf{Final-model macro AUC} & \textbf{Overall AUC} & \textbf{Old} & \textbf{New-warm@3} & \textbf{NLL} & \textbf{ECE} \\
\midrule
100 sequences & \textbf{0.74364 $\pm$ 0.00061} & \textbf{0.74393 $\pm$ 0.00044} & \textbf{0.74296 $\pm$ 0.00039} & \textbf{0.74368 $\pm$ 0.00286} & \textbf{0.56805 $\pm$ 0.00219} & \textbf{0.02684 $\pm$ 0.00062} \\
\rowcolor{tblstripe}
500 sequences & 0.74080 $\pm$ 0.00055 & 0.74139 $\pm$ 0.00053 & 0.74109 $\pm$ 0.00052 & 0.73800 $\pm$ 0.00110 & 0.57448 $\pm$ 0.00082 & 0.02881 $\pm$ 0.00127 \\
\midrule
500 $-$ 100 & -0.00285 $\pm$ 0.00054 & -0.00254 $\pm$ 0.00044 & -0.00187 $\pm$ 0.00050 & -0.00568 $\pm$ 0.00240 & 0.00644 $\pm$ 0.00170 & 0.00197 $\pm$ 0.00186 \\
\bottomrule
\end{tabular}%
}
\end{table*}

Tables~\ref{tab:fairness_accounting} and~\ref{tab:sttd_telemetry} record the EdNet objective budget and measured resource telemetry for online STTD, showing why equal storage capacity does not equalize forward counts or supervision type. Table~\ref{tab:ednet_storage_sensitivity} further isolates configured reservoir capacity on EdNet: raising configured capacity from $100$ to $500$ sequences at a fixed replay rate slightly decreases both overall AUC ($-0.00254$) and final-model macro AUC ($-0.00285$) while raising NLL and ECE, showing that larger configured buffers do not automatically improve replay under a fixed injection rate.

\subsection{Sensitivity and Resource-Matched Replay Controls}

\begin{table*}[t]
\centering
\small
\caption{Three-seed Assist2009 STTD sensitivity under the strict protocol with batch size 128. These runs characterize sensitivity and resource cost under a training family that differs from the primary five-seed Assist2009 setting (batch size 64); they are not used to select or redefine the primary configuration. Bold marks the best Overall AUC and Final-model macro AUC per sweep.}
\label{tab:sttd_sensitivity}
\begin{tabular}{llccccc}
\toprule
\rowcolor{tblhead}
\textbf{Sweep} & \textbf{Setting} & \textbf{Overall AUC} & \textbf{Final-model macro AUC} & \textbf{ECE} & \textbf{Peak alloc.} & \textbf{Peak reserved} \\
\midrule
\multirow{4}{*}{Loss weight} & $\lambda_{\mathrm{traj}}=0.1$ & 0.74559 $\pm$ 0.00045 & 0.71275 $\pm$ 0.00134 & 0.09318 & 5.44 GiB & 7.08 GiB \\
 & \cellcolor{tblstripe}$\lambda_{\mathrm{traj}}=0.5$ & \cellcolor{tblstripe}0.77015 $\pm$ 0.00394 & \cellcolor{tblstripe}0.73520 $\pm$ 0.00264 & \cellcolor{tblstripe}0.11901 & \cellcolor{tblstripe}5.44 GiB & \cellcolor{tblstripe}7.08 GiB \\
 & $\lambda_{\mathrm{traj}}=1.0$ & 0.77786 $\pm$ 0.00370 & 0.74251 $\pm$ 0.00265 & 0.14586 & 5.44 GiB & 7.08 GiB \\
 & \cellcolor{tblstripe}$\lambda_{\mathrm{traj}}=2.0$ & \cellcolor{tblstripe}\textbf{0.78008 $\pm$ 0.00222} & \cellcolor{tblstripe}\textbf{0.74420 $\pm$ 0.00313} & \cellcolor{tblstripe}0.16160 & \cellcolor{tblstripe}5.44 GiB & \cellcolor{tblstripe}7.08 GiB \\
\midrule
\multirow{3}{*}{Probe budget} & 100 probes & 0.75357 $\pm$ 0.00637 & 0.72003 $\pm$ 0.00554 & 0.10245 & 5.44 GiB & 7.08 GiB \\
 & \cellcolor{tblstripe}500 probes & \cellcolor{tblstripe}\textbf{0.77015 $\pm$ 0.00394} & \cellcolor{tblstripe}\textbf{0.73520 $\pm$ 0.00264} & \cellcolor{tblstripe}0.11901 & \cellcolor{tblstripe}5.44 GiB & \cellcolor{tblstripe}7.08 GiB \\
 & 2000 probes & 0.76728 $\pm$ 0.00830 & 0.73279 $\pm$ 0.00675 & 0.11514 & 5.44 GiB & 7.08 GiB \\
\bottomrule
\end{tabular}
\end{table*}

Table~\ref{tab:sttd_sensitivity} characterizes hyperparameter sensitivity on Assist2009 under a separate three-seed batch-128 family (final-model evaluation). Raising $\lambda_{\mathrm{traj}}$ from $0.1$ to $2.0$ increases AUC while steadily raising ECE from $0.094$ to $0.161$, exposing a ranking-calibration trade-off. Varying probe capacity across $100$, $500$, and $2{,}000$ sequences shows no monotonic ordering in AUC and nearly constant peak memory. The primary configuration ($\lambda_{\mathrm{traj}}=0.5$, $500$ probes) is fixed independently of these sweeps.

\begin{table*}[t]
\centering
\small
\caption{Schedule-matched Assist2009 DKT resource accounting over five seeds. All arms share the same split, capacity, optimizer, and current-task update schedule. STTD and matched-label BCE attach one 64-sequence historical probe batch per current update; reservoir replay attaches 64 historical sequences per current update. Values are means over seeds 42--46. Bold and underline mark the best and second-best values for Final-model macro AUC (higher) and NLL (lower). This table does not claim a fully token- or compute-matched replay curve.}
\label{tab:e3_schedule_accounting}
\begin{tabular}{lccccccc}
\toprule
\rowcolor{tblhead}
\textbf{Method} & \textbf{Final-model macro AUC} & \textbf{NLL} & \textbf{Train tokens} & \textbf{Hist. tokens} & \textbf{Stud./Teach. fwd} & \textbf{Seconds} & \textbf{Peak MB} \\
\midrule
Sequential FT & 0.70284 & 0.55131 & 1803855 & 0 & 0/0 & 104.7 & 5541 \\
\rowcolor{tblhi}
Hidden-only STTD & \textbf{0.73406} & \textbf{0.53155} & 1803855 & 617498 & 225/225 & 161.7 & 5648 \\
Matched-label BCE & \underline{0.72117} & \underline{0.53224} & 1803855 & 617498 & 225/225 & 133.8 & 5662 \\
\rowcolor{tblstripe}
Reservoir replay & 0.71433 & 0.53852 & 2442472 & 638617 & 0/0 & 91.2 & 8244 \\
\bottomrule
\end{tabular}
\end{table*}

\begin{table*}[t]
\centering
\small
\caption{Token/step-matched historical-replay curve on Assist2009 DKT over five seeds. All arms share the same split, capacity, optimizer, and current-task update count. Full-token matched replay reuses the deterministic STTD historical-probe schedule and matches historical valid tokens and optimizer steps seed by seed; half-token matched replay injects on every second update. Bold and underline mark the best and second-best values for Final-model macro AUC (higher) and NLL (lower). Student/teacher forward counts remain unmatched because direct replay has no teacher.}
\label{tab:e3_token_step_curve}
\begin{tabular}{lccccccc}
\toprule
\rowcolor{tblhead}
\textbf{Method} & \textbf{Final-model macro AUC} & \textbf{NLL} & \textbf{Current tokens} & \textbf{Hist. tokens} & \textbf{Stud./Teach. fwd} & \textbf{Seconds} & \textbf{Peak MB} \\
\midrule
Sequential FT & 0.70284 & 0.55131 & 1803855 & 0 & 0/0 & 104.7 & 5541 \\
\rowcolor{tblstripe}
Half-token matched replay & 0.71737 & 0.53592 & 1803855 & 316613 & 0/0 & 91.5 & 8244 \\
Full-token matched replay & \underline{0.71976} & \underline{0.53308} & 1803855 & 617498 & 0/0 & 64.7 & 8244 \\
\rowcolor{tblhi}
Hidden-only STTD & \textbf{0.73406} & \textbf{0.53155} & 1803855 & 617498 & 225/225 & 161.7 & 5648 \\
\bottomrule
\end{tabular}
\end{table*}

\begin{table*}[t]
\centering
\small
\caption{Cached-target continual-learning controls on Assist2009 DKT over five seeds. DER stores frozen scalar logits and feature replay stores recurrent hidden states for 500 historical sequences after each task, then applies one 64-sequence auxiliary batch per current update. Hist. tokens count replayed learning tokens for replay arms and probe tokens for STTD. Capture/teacher forwards are listed in the last forward column for cached arms and STTD, respectively. Bold and underline mark the best and second-best values for Final-model macro AUC (higher) and NLL (lower).}
\label{tab:e3_cached_replay}
\begin{tabular}{lccccccc}
\toprule
\rowcolor{tblhead}
\textbf{Method} & \textbf{Final-model macro AUC} & \textbf{NLL} & \textbf{Hist. tokens} & \textbf{Student fwd} & \textbf{Capt./Teach. fwd} & \textbf{Seconds} & \textbf{Peak/Buf. MB} \\
\midrule
Sequential FT & 0.70284 & 0.55131 & 0 & 0 & 0 & 104.7 & 5541/-- \\
\rowcolor{tblstripe}
Reservoir replay & 0.71433 & 0.53852 & 638617 & 0 & 0 & 91.2 & 8244/-- \\
Full-token matched replay & 0.71976 & \underline{0.53308} & 617498 & 0 & 0 & 64.7 & 8244/-- \\
\rowcolor{tblstripe}
DER (logit cache) & 0.71690 & 0.54650 & 635658 & 225 & 105 & 103.8 & 5584/7.4 \\
Feature replay & \textbf{0.73650} & 0.53802 & 635658 & 225 & 105 & 88.5 & 5569/82.9 \\
\rowcolor{tblhi}
Hidden-only STTD & \underline{0.73406} & \textbf{0.53155} & 617498 & 225 & 225 & 161.7 & 5648/-- \\
\bottomrule
\end{tabular}
\end{table*}

Tables~\ref{tab:e3_schedule_accounting}, \ref{tab:e3_token_step_curve}, and~\ref{tab:e3_cached_replay} report complementary final-model replay controls on Assist2009 that successively constrain current-task schedules, matched historical tokens and optimizer steps, and fixed $500$-sequence cached targets. Across these controls, matched historical-label replay and DER remain below hidden-only STTD on ranking, whereas feature replay achieves competitive or slightly higher AUC at the expense of worse NLL and a larger state buffer, matching the boundary-visible trade-off documented in Table~\ref{tab:a09_boundary_comparisons}.

\subsection{Statistical, Calibration, and Conditionality Audits}

\begin{table*}[t]
\centering
\small
\caption{Probe-schedule and forward-pass accounting on Assist2009. Bold marks the highest Overall AUC. The unused teacher pass matches forward counts but supplies no learning signal, so it is an accounting control rather than a natural replay baseline.}
\label{tab:round3_probe_accounting}
\begin{tabular}{lrrrr}
\toprule
\rowcolor{tblhead}
\textbf{Objective} & \textbf{Overall AUC} & \textbf{Probe tokens} & \textbf{Student/teacher} & \textbf{Wall time (s)} \\
\midrule
\rowcolor{tblhi}
Trajectory matching & \textbf{0.76973 $\pm$ 0.00399} & 617,498 & 225/225 & 36.80 $\pm$ 0.79 \\
\rowcolor{tblstripe}
Matched historical labels & 0.75394 $\pm$ 0.00354 & 617,498 & 225/0 & 44.51 $\pm$ 0.89 \\
Labels + unused teacher pass & 0.75394 $\pm$ 0.00354 & 617,498 & 225/225 & 46.24 $\pm$ 0.89 \\
\bottomrule
\end{tabular}
\end{table*}

\begin{table*}[t]
\centering
\small
\caption{AUC under task-macro, interaction-micro, and learner-macro aggregation. Values are five-seed mean $\pm$ standard deviation. Bold marks the higher AUC within each two-arm comparison. The final column gives the envelope of seed-wise paired learner-cluster bootstrap 95\% intervals for the interaction-micro AUC difference of the first arm minus the second arm. Bootstrap uncertainty is conditional on fixed predictions and is not combined with optimization-seed variation.}
\label{tab:round3_learner_statistics}
\resizebox{\textwidth}{!}{%
\begin{tabular}{llcccc}
\toprule
\rowcolor{tblhead}
\textbf{Comparison} & \textbf{Arm} & \textbf{Task macro} & \textbf{Interaction micro} & \textbf{Learner macro} & \textbf{Bootstrap 95\% CI (first $-$ second)} \\
\midrule
Assist2009: Shared OOV / Global frozen & Shared OOV & 0.64339 $\pm$ 0.00777 & 0.71266 $\pm$ 0.00626 & \textbf{0.57601 $\pm$ 0.01126} & -- \\
\rowcolor{tblstripe}
 & Global frozen & \textbf{0.65226 $\pm$ 0.00368} & \textbf{0.71458 $\pm$ 0.00424} & 0.57509 $\pm$ 0.00816 &  \\
\midrule
Assist2012: Shared OOV / Global frozen & Shared OOV & 0.64248 $\pm$ 0.00350 & 0.63901 $\pm$ 0.00354 & 0.61794 $\pm$ 0.00420 & -- \\
\rowcolor{tblstripe}
 & Global frozen & \textbf{0.64302 $\pm$ 0.00125} & \textbf{0.63946 $\pm$ 0.00083} & \textbf{0.62029 $\pm$ 0.00102} &  \\
\midrule
Assist2009: Sequential FT / STTD & Sequential FT & 0.62491 $\pm$ 0.00824 & 0.67229 $\pm$ 0.00305 & 0.57754 $\pm$ 0.01002 & all five $<0$; $[-0.0557, -0.0243]$ \\
\rowcolor{tblstripe}
 & All-step STTD & \textbf{0.64741 $\pm$ 0.00774} & \textbf{0.71227 $\pm$ 0.00354} & \textbf{0.58839 $\pm$ 0.00950} &  \\
\bottomrule
\end{tabular}%
}
\end{table*}

\begin{table*}[t]
\centering
\small
\caption{Three-seed scalar-temperature audit on Assist2009. A positive temperature is fitted on the current-task validation split and applied unchanged to seen-task test predictions. Reported differences are temperature-scaled STTD minus temperature-scaled sequential fine-tuning. Bold marks the more favorable difference per column.}
\label{tab:temperature_audit}
\begin{tabular}{lcccc}
\toprule
\rowcolor{tblhead}
\textbf{Setting} & \textbf{Raw $\Delta$AUC} & \textbf{TS $\Delta$NLL} & \textbf{TS $\Delta$Brier} & \textbf{TS $\Delta$ECE} \\
\midrule
$\lambda_{\mathrm{traj}}=1$ & +0.02910 & -0.03226 & \textbf{-0.00953} & +0.00711 \\
\rowcolor{tblstripe}
$\lambda_{\mathrm{traj}}=2$ & \textbf{+0.03133} & \textbf{-0.03316} & -0.00869 & +0.01572 \\
\bottomrule
\end{tabular}
\end{table*}

\begin{table*}[t]
\centering
\small
\caption{Descriptive conditionality screen over 15 dataset-task points formed from five-seed means on Assist2009, Assist2012, and EdNet. Transition tasks are the four post-initial tasks in each five-task stream ($n=12$). Spearman correlations relate stream statistics to the STTD-versus-sequential final-model macro-AUC gain. Direction-consistent means that the three dataset-level transition-task correlations share the same sign. Bold marks the highest absolute transition-task $\rho$.}
\label{tab:conditionality}
\begin{tabular}{lccc}
\toprule
\rowcolor{tblhead}
\textbf{Predictor} & \textbf{All-task $\rho$} & \textbf{Transition-task $\rho$} & \textbf{Direction-consistent} \\
\midrule
Past-item interaction ratio & 0.266 & -0.427 & no \\
\rowcolor{tblstripe}
Past-item unique ratio & 0.230 & -0.497 & no \\
Past-item interaction count & 0.104 & \textbf{-0.741} & no \\
\rowcolor{tblhi}
Probe repetition & 0.115 & -0.720 & yes \\
Cumulative-sequential seen gap & 0.791 & 0.594 & yes \\
\bottomrule
\end{tabular}
\end{table*}

\begin{figure}[t]
    \centering
    \includegraphics[width=0.92\columnwidth]{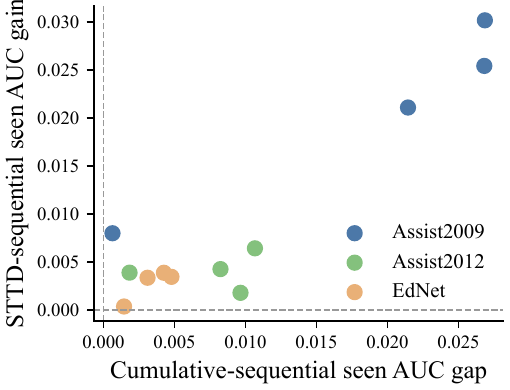}
    \caption{Descriptive conditionality scatter over the four post-initial tasks ($n=12$ points). Each point is a dataset-task five-seed mean under final-model evaluation. The horizontal axis is the cumulative-sequential AUC gap and the vertical axis is the STTD-versus-sequential AUC gain. The pattern reflects retrospective headroom rather than a deployment-time predictor.}
    \Description{Scatter plot of twelve post-initial dataset-task points comparing the cumulative-sequential AUC gap on the horizontal axis against the STTD-versus-sequential AUC gain on the vertical axis.}
    \label{fig:conditionality_scatter}
\end{figure}

Table~\ref{tab:round3_probe_accounting} verifies that adding an unused frozen-teacher forward pass equalizes forward counts with STTD without altering predictions. Table~\ref{tab:round3_learner_statistics} confirms that the Assist2009 expanded-stream STTD advantage holds across task-macro, interaction-micro, and learner-macro aggregations, with negative seed-wise conditional learner-cluster bootstrap intervals for sequential minus STTD in every seed, while Shared-OOV versus Global-frozen differences remain small and inconsistent across aggregations. Table~\ref{tab:temperature_audit} shows that scalar validation temperature scaling improves NLL and Brier score for STTD at $\lambda_{\mathrm{traj}} \in \{1.0, 2.0\}$ while leaving a positive ECE gap relative to sequential fine-tuning, ruling out uniform logit rescaling as the sole calibration difference. Table~\ref{tab:conditionality} and Figure~\ref{fig:conditionality_scatter} summarize descriptive stream correlations across $15$ dataset-task points ($n=12$ post-initial transitions): probe repetition correlates negatively with STTD gain across all three datasets, whereas the cumulative-sequential gap correlates positively as a retrospective measure of headroom.

\subsection{Low-Memory Assist2012 Replay and DKVMN Boundary}

\begin{table*}
\centering
\scriptsize
\caption{Assist2012 low-memory replay under the strict protocol. Both arms use a 500-sequence reservoir, eight replay slots per batch, batch size 8, and five epochs. Only replay injects historical samples. Values are mean $\pm$ standard deviation. Bold marks the better value per metric.}
\label{tab:assist2012_lowmem_replay}
\resizebox{2\columnwidth}{!}{%
\begin{tabular}{lccccccc}
\toprule
\rowcolor{tblhead}
\textbf{Method} & \textbf{Final-model macro AUC} & \textbf{Overall AUC} & \textbf{Old} & \textbf{New-warm@3} & \textbf{NLL} & \textbf{Brier} & \textbf{ECE} \\
\midrule
Sequential FT & \textbf{0.65746 $\pm$ 0.00105} & \textbf{0.65731 $\pm$ 0.00113} & \textbf{0.65979 $\pm$ 0.00145} & \textbf{0.65465 $\pm$ 0.00070} & \textbf{0.63478 $\pm$ 0.00231} & \textbf{0.21389 $\pm$ 0.00093} & \textbf{0.10266 $\pm$ 0.00223} \\
\rowcolor{tblstripe}
Storage-matched replay & 0.65201 $\pm$ 0.00164 & 0.65145 $\pm$ 0.00174 & 0.65571 $\pm$ 0.00109 & 0.64333 $\pm$ 0.00179 & 0.68362 $\pm$ 0.00376 & 0.22277 $\pm$ 0.00188 & 0.12678 $\pm$ 0.00324 \\
\midrule
\rowcolor{tblwarn}
Replay $-$ sequential & -0.00545 $\pm$ 0.00189 & -0.00586 $\pm$ 0.00179 & -0.00408 $\pm$ 0.00089 & -0.01132 $\pm$ 0.00195 & 0.04884 $\pm$ 0.00391 & 0.00888 $\pm$ 0.00180 & 0.02412 $\pm$ 0.00238 \\
\bottomrule
\end{tabular}%
}
\end{table*}

\begin{table*}
\centering
\small
\caption{Resource accounting for the Assist2012 storage-matched low-memory replay comparison. Memory values are converted from peak CUDA bytes.}
\label{tab:assist2012_lowmem_resource}
\begin{tabular}{lcccccc}
\toprule
\rowcolor{tblhead}
\textbf{Method} & \textbf{Wall time (s)} & \textbf{Train seq.} & \textbf{Replay tokens} & \textbf{Replay/current} & \textbf{Peak alloc.} & \textbf{Peak reserved} \\
\midrule
Sequential FT & 1835 $\pm$ 111 & 254,935 & 0 & 0.00 & 1.30 $\pm$ 0.00 & 1.53 \\
\rowcolor{tblstripe}
Storage-matched replay & 2168 $\pm$ 77 & 436,855 & 7,626,133 & 1.03 $\pm$ 0.04 & 2.25 $\pm$ 0.00 & 2.47 \\
\midrule
\rowcolor{tblwarn}
Replay $-$ sequential & 332 $\pm$ 56 & 181,920 & 7,626,133 & 1.03 $\pm$ 0.04 & 0.95 $\pm$ 0.00 & 0.94 \\
\bottomrule
\end{tabular}
\end{table*}

\begin{table*}[t]
\centering
\small
\caption{Three-seed Assist2009 DKVMN boundary comparison between hidden-only STTD and a configured replay-like comparator. The comparison changes objective, historical storage, and step budget together, so it is an empirical boundary rather than a single-factor causal control. Bold marks the better value per metric.}
\label{tab:dkvmn_boundary}
\begin{tabular}{lccccc}
\toprule
\rowcolor{tblhead}
\textbf{Method} & \textbf{Final-model macro AUC} & \textbf{Overall AUC} & \textbf{NLL} & \textbf{Brier} & \textbf{ECE} \\
\midrule
Hidden-only STTD & 0.66607 & 0.69543 & \textbf{0.56551} & \textbf{0.18726} & \textbf{0.06364} \\
\rowcolor{tblstripe}
Configured replay-like & \textbf{0.70296} & \textbf{0.72881} & 0.81210 & 0.22034 & 0.18212 \\
\bottomrule
\end{tabular}
\end{table*}

Tables~\ref{tab:assist2012_lowmem_replay} and~\ref{tab:assist2012_lowmem_resource} provide the full slice and resource breakdown for the Assist2012 batch-8 low-memory replay pair included in Table~\ref{tab:assist2012_baselines}. Injecting eight historical replay sequences per batch lowers final-model macro AUC ($-0.00545$) and overall AUC ($-0.00586$), degrades Old and New-warm@3 slices, worsens NLL, Brier score, and ECE, adds roughly $332$ seconds of wall time, injects over $7.6$ million replay tokens, and raises peak allocated memory from $1.30$ to $2.25$\,GiB. Table~\ref{tab:dkvmn_boundary} documents the three-seed Assist2009 DKVMN comparison, where a configured replay-like comparator attains higher ranking AUC than hidden-only STTD ($0.703$ vs.\ $0.666$) at the cost of worse NLL, Brier score, and ECE.

\subsection{Code and Reproducibility}

To support transparent evaluation and reproducibility, the benchmark protocol implementation, dynamic vocabulary mapping, sequence causality and visibility audit utilities, and model training scripts will be made publicly available upon completion of the codebase release. The released package covers the protocol specification, audit verification pipeline, and continual training wrappers; raw third-party educational datasets remain subject to their original distribution terms.

\end{document}